%% file: main.tex
\pdfoutput=1
\documentclass[11pt]{article}
\usepackage[T1]{fontenc}
\usepackage{lmodern}
\DeclareTextFontCommand{\textsc}{\normalfont\scshape}
\newcommand{\arxiv}[1]{#1}
\newcommand{\iclr}[1]{}

\usepackage{xcolor}

\PassOptionsToPackage{table,dvipsnames}{xcolor}

\input{math_commands.tex}

\input{arxiv_style.tex}
\usepackage{url}
\usepackage{algorithmicx}
\usepackage{algorithm}
\usepackage{algpseudocode}
\usepackage{float}
\usepackage{graphicx}
\usepackage{wrapfig}
\usepackage[font=footnotesize]{caption}
\usepackage{needspace}
\usepackage{enumitem}
\usepackage[most]{tcolorbox}
\usepackage{tabularx}
\usepackage{booktabs}
\usepackage{array}
\usepackage{titletoc}

\newtcolorbox{abstbox}[1]{%
  enhanced, breakable, colback=black!4, colframe=black, coltitle=white,
  colbacktitle=black, fonttitle=\bfseries\small, title={#1},
  fontupper=\footnotesize, arc=1.2mm, boxrule=0.9pt, left=3mm, right=3mm, top=2mm, bottom=2mm,
  before skip=8pt, after skip=8pt}
\newtcblisting{promptbox}[1]{%
  enhanced, breakable, colback=black!4, colframe=black, coltitle=white,
  colbacktitle=black, fonttitle=\bfseries\small, title={#1},
  arc=1.2mm, boxrule=0.9pt, left=3mm, right=3mm, top=2mm, bottom=2mm,
  before skip=8pt, after skip=8pt, listing only, listing engine=listings,
  listing options={basicstyle=\ttfamily\fontsize{7.5}{8.5}\selectfont,
    breaklines=true,
    breakatwhitespace=true, columns=fullflexible, keepspaces=true,
    showstringspaces=false}}

\definecolor{takeawaybackground}{HTML}{EFF5F8}
\tcbset{takeaway style/.style={
  enhanced,
  colback=takeawaybackground,
  colframe=black,
  colbacktitle=black,
  coltitle=white,
  fonttitle=\bfseries,
  attach boxed title to top left={xshift=4mm,yshift=-\tcboxedtitleheight/2},
  boxed title style={boxrule=0pt,arc=1pt,left=2mm,right=2mm,top=.5mm,bottom=.5mm},
  top=4mm,
  before skip=10pt,after skip=6pt
}}
\newtcolorbox{takeaway}[1][Takeaway]{takeaway style,title={#1}}

\definecolor{propblue}{RGB}{70,105,145}
\definecolor{propbluebg}{RGB}{245,248,252}
\definecolor{takeawayframe}{RGB}{164,127,62}
\definecolor{takeawaytitle}{RGB}{245,233,207}
\definecolor{takeawaybg}{RGB}{253,250,243}

\newtcbtheorem{propositionbox}{Proposition}%
{
    colback=takeawaybg,
    colframe=takeawayframe,
    colbacktitle=takeawaytitle,
    coltitle=black!85,
    fonttitle=\bfseries,
    boxrule=0.6pt,
    arc=2pt,
    left=6pt,
    right=6pt,
    top=6pt,
    bottom=6pt
}{prop}

\newif\ifdraftnotes
\draftnotestrue

\newtheorem*{proposition*}{Proposition}
\newtheorem*{theoremformal}{Theorem~\ref{thm:power-utilities} (formal statement)}
\theoremstyle{definition}
\theoremstyle{plain}

\title{Learning Controllable Trade-offs in Language Models
\thanks{Project website, code, and other assets: \url{https://zanette-labs.github.io/PowerRL/}}
}

\author{%
  \begin{tabular}{@{}ccc@{}}
    \textbf{Xuecheng Liu}$^{1}$\thanks{Correspondence: X.~Liu (\texttt{xuechen2@andrew.cmu.edu}) and A.~Zanette (\texttt{azanette@andrew.cmu.edu}).} &
    \textbf{Xinyi Yang}$^{1}$ &
    \textbf{Stefano Viel}$^{2}$ \\[0.3em]
    \textbf{Daman Arora}$^{1}$ &
    \textbf{Fahim Tajwar}$^{1}$ &
    \textbf{Andrea Zanette}$^{1}$
  \end{tabular}
  \\[0.5em]
  $^{1}$Carnegie Mellon University\qquad $^{2}$Tufa Labs
}
\hypersetup{%
  pdftitle={Learning Controllable Trade-offs in Language Models},
  pdfauthor={Xuecheng Liu, Xinyi Yang, Stefano Viel, Daman Arora, Fahim Tajwar, Andrea Zanette}%
}
\date{}
\newcommand{\fitwidth}[1]{\sbox0{#1}\ifdim\wd0>\textwidth\resizebox{\textwidth}{!}{\usebox0}\else\usebox0\fi}
\newcommand{\incfig}[2]{\IfFileExists{#1.pdf}{\includegraphics[#2]{#1}}{\fbox{\parbox{0.9\linewidth}{\centering\vspace{2em}missing figure: \texttt{\detokenize{#1}}\vspace{2em}}}}\ignorespaces}

\setlist[itemize]{nosep,leftmargin=1.4em}
\setlist[enumerate]{nosep,leftmargin=1.6em}

\expandafter\def\expandafter\UrlBreaks\expandafter{\UrlBreaks\do\-}
\begin{document}

\maketitle

\begin{abstract}

Successful deployment of language models requires balancing competing objectives, such as accuracy and cost, according to user preferences. A natural approach is to use reinforcement learning with a linear combination of rewards, each encoding a desired behavior. In practice, however, this approach can cause models to neglect entire objectives or fail to respond to changes in preference weights. We trace this failure to the incentives induced by the optimization dynamics: linear reward objectives provide no additional incentive to improve an objective as it falls behind. We show that concave power utilities uniquely induce stable, scale-invariant balances within a class of separable objectives. This characterization leads to PowerRL, a family of reinforcement learning methods that adaptively emphasize underperforming objectives through a simple modification of advantage computation. PowerRL supports both binary and continuous rewards and enables a single model to learn multiple preferences in one training run. Across reasoning effort control, code debugging, and agentic search, PowerRL achieves better trade-offs, as measured by Pareto hypervolume, than both general-purpose and task-specific methods on all seven application benchmarks.

\end{abstract}

\begin{figure}[H]
  \centering
  \includegraphics[width=\textwidth]{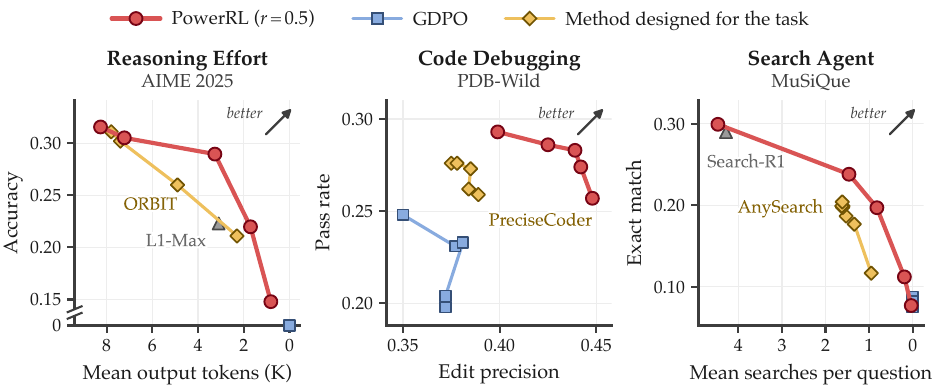}
  \caption{\textbf{PowerRL's frontier Pareto-dominates the method designed for each task.}}
  \label{fig:teaser}
\end{figure}

\section{Introduction}
\label{sec:intro}
A language model should accommodate different user preferences.
For example, a reasoning model should trade off accuracy and inference
cost according to how much a user is willing to spend on a
problem~\citep{arora2025efficient,liang2026orbit}.
The standard approach is to train with reinforcement learning using
a weighted sum of rewards, one for each objective~\citep{roijers2013survey}.
In practice, however, we find that these weights do not reliably
control the resulting trade-off~\citep[see also][]{ichihara2026mogrpo}.
The model may collapse to short but mostly incorrect answers (\cref{fig:gsm8k-reliability}), or
continue reasoning at length despite penalties on cost.
In other settings, changing the weights leaves its behavior largely unchanged (\cref{fig:train-search}).
More generally, obtaining useful trade-offs can require careful reward tuning
and task-specific training procedures~\citep{liu2025laser,liang2026orbit}.
We seek a general explanation of these failures and a simple way
to address them.
This motivates our central question:
\begin{center}
\textbf{How can we train a single model to offer controllable trade-offs\\
among competing objectives?}
\end{center}

We trace this difficulty to a fundamental limitation of the linear reward
objective.
Suppose we care equally about correctness and brevity, but the model
already produces short answers and rarely gets them right.
At that point, training should place greater emphasis on correctness.
Yet the standard linear objective assigns the same value to a given improvement in
accuracy whether accuracy is high or low.
It therefore provides no additional incentive to improve correctness
as that objective falls behind.

This suggests a simple remedy: make an objective increasingly worth
improving as its success rate falls. In other words,
\emph{the weights should specify a preferred relative balance, and the
objective should encourage a return to it.}
We also want the preferred balance to stay the same when all attainable success rates increase by the same factor.
Together, these two requirements single out the family of concave power utilities~\citep[cf.][]{mo2000fair,borst2013isoelasticity}.
We call the resulting method PowerRL.

Building on a power-series approach~\citep{tajwar2026maxrl,ramasubramanian2026tailrl}, we derive a closed-form gradient
estimator for the PowerRL objective that supports both binary and continuous rewards.
PowerRL can thus be implemented by changing only the advantage
computation of existing RL
algorithms~\citep{kool2019buy,ahmadian2024rloo,shao2024deepseekmath}.
Since the balance specified by PowerRL varies smoothly with the
preference weights, we can train a single model conditioned on
multiple preferences.
At inference time, users select their desired trade-off through
the prompt~\citep{yang2024ric,guo2024cpo}.

We evaluate PowerRL on three post-training tasks: reasoning effort control, code debugging, and agentic search~\citep{wang2025otc}.
In each application, we compare PowerRL with GDPO~\citep{liu2026gdpo}, a general-purpose method for multi-objective RL.
We also compare with ORBIT~\citep{liang2026orbit} for reasoning effort control, PreciseCoder~\citep{zhan2026precisecoder} for code debugging, and AnySearch~\citep{sun2026anysearch} for agentic search.
Across all three tasks, we use the same algorithm and simply plug in a reward for each objective.
Without additional reward shaping or specialized training curricula, PowerRL achieves the largest Pareto hypervolume among the evaluated methods on all seven benchmarks (\cref{fig:teaser}; \cref{tab:effort-hv,tab:pdb-hv,tab:search-hv}).
In reasoning effort control, it improves on ORBIT, a state-of-the-art method that uses four RL stages followed by multi-teacher distillation.
A single PowerRL training stage achieves higher accuracy with up to 33\% fewer tokens at the middle preference setting.

\section{Understanding Objective Balance}
\label{sec:objective-balance}

We want to understand whether a training method responds when one objective falls behind.
If correctness and brevity matter equally, but a model already gives short answers and rarely gets them right, training should place greater value on improving correctness.
We first identify the incentives induced by the update, then examine whether they encourage a return toward a preferred balance. This will tell us what PowerRL needs to change.

\paragraph{Setup.}
Let \(x\sim\rho\) be a prompt and \(y\sim\pi_\theta(\cdot\mid x)\)
a response. We consider \(m\) objectives with binary rewards
\(R_i(x,y)\in\{0,1\}\); we return to continuous rewards when
introducing the algorithm. The success rate of objective \(i\) is
\[
    p_i(x)
    =
    \Pr_{y\sim\pi_\theta(\cdot\mid x)}
    \bigl[R_i(x,y)=1\bigr].
\]
For a fixed prompt, we omit \(x\) and write \(p=(p_1,\ldots,p_m)\).
A user expresses preferences through nonnegative weights
\(\lambda=(\lambda_1,\ldots,\lambda_m)\), with
\(\sum_i\lambda_i=1\). The standard approach maximizes a weighted
sum of rewards,
\begin{equation}
    J_{\mathrm{RL}}(\theta;\lambda)
    =
    \mathbb{E}_{x\sim\rho,\,y\sim\pi_\theta(\cdot\mid x)}
    \left[\sum_{i=1}^{m}\lambda_iR_i(x,y)\right]
    =
    \mathbb{E}_{x\sim\rho}
    \left[\sum_{i=1}^{m}\lambda_ip_i(x)\right].
    \label{eq:weighted-reward}
\end{equation}

\paragraph{Implicit utilities.}
\label{sec:implicit}
Equation~\eqref{eq:weighted-reward} specifies the weighted reward, but the gradient used in training also depends on how rewards are turned into advantages.
RLOO~\citep{kool2019buy,ahmadian2024rloo}, GRPO~\citep{shao2024deepseekmath}, and GDPO~\citep{liu2026gdpo} compute advantages from groups of responses to the same prompt, and their normalization choices can amplify one objective relative to another.
To compare these methods, we express the resulting update through a utility of the success rates.
For binary rewards with \(0<p_i<1\), in the large-group limit, their expected updates on a fixed prompt are proportional to the gradient of a utility,
\begin{equation}
    U(p)=\sum_{i=1}^{m}\lambda_i h(p_i),
    \qquad
    \nabla_\theta U(p)
    =
    \sum_{i=1}^{m}\lambda_i h'(p_i)\nabla_\theta p_i.
    \label{eq:direction}
\end{equation}

\begin{wraptable}{r}{0.40\linewidth}
  \vspace{-\intextsep}
  \centering
  \caption{Implicit utilities for binary rewards.}
  \label{tab:implicit-utilities}
  \small
  \begin{tabular}{@{}lcc@{}}
    \toprule
    Method & \(h(p)\) & \(h'(p)\) \\
    \midrule
    RLOO & \(p\) & \(1\) \\
    GRPO & \(p\) & \(1\) \\
    GDPO & \(2\arcsin\sqrt{p}\) & \(1/\sqrt{p(1-p)}\) \\
    \bottomrule
  \end{tabular}
\end{wraptable}
The coefficient \(\lambda_i h'(p_i)\) tells us how much the update values a small increase in objective \(i\)'s success rate, relative to the other objectives.
We call \(h\) the method's \emph{implicit utility} because it describes the incentives induced by the advantage computation, and \(h'(p_i)\) its \emph{marginal utility}.
The shape of \(h'\) tells us whether training places more value on improving an objective as its success rate falls.
\Cref{tab:implicit-utilities} lists both functions for each method. \aref{app:implicit} derives them and discusses finite groups and normalization.

\Needspace{13\baselineskip}
\begin{wrapfigure}[12]{r}{0.46\linewidth}
  \vspace{-\dimexpr\intextsep+10pt\relax}
  \centering
  \includegraphics[width=\linewidth]{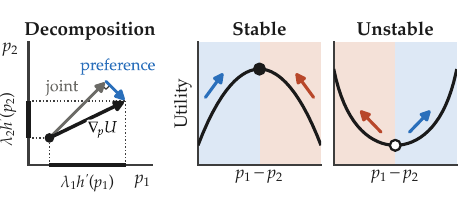}
  \setlength{\abovecaptionskip}{3pt}
  \let\normalsize\footnotesize
  \caption{Left, the joint and preference components of $\nabla_p U$. Right, the preference points toward a stable balance and away from an unstable one.}
  \label{fig:stability}
  \label{fig:decomposition-stability}
\end{wrapfigure}
\paragraph{From incentives to balance.}
The marginal utilities tell us how much each objective is worth
improving.
For two objectives, the utility gradient $\nabla_p U$ can be
decomposed along two orthogonal directions: the joint direction
$(1,1)$, which captures the incentive to improve both objectives, and the preference direction $(1,-1)$, which
captures the relative difference.
To see what this means for a trade-off, take correctness as
objective 1 and brevity as objective 2. Their advantage difference is proportional to
\begin{equation}
    g_- = \lambda_1 h'(p_1) - \lambda_2 h'(p_2).
    \label{eq:preference-component}
\end{equation}
When $g_- > 0$, the gradient favors objective 1 (correctness);
when $g_- < 0$, it favors objective 2 (brevity).
We call $g_-$ the \emph{preference component} (\cref{fig:decomposition-stability}, left).

We call the set where \(g_-=0\) the \emph{balance} of the utility.
At balance, the long correct answer and the short incorrect answer receive the same advantage.
To assess whether this balance resists deviations, consider exchanging a small amount of success between the objectives while keeping \(p_1+p_2\) fixed.
The balance is \emph{stable} if the preference opposes these shifts: it favors correctness after a shift toward brevity, and brevity after a shift toward correctness (\cref{fig:decomposition-stability}, right).
\aref{app:shaping} gives the full decomposition and analysis.\footnote{The advantage of a short, correct answer over a long, incorrect one is proportional to \(g_+=\lambda_1h'(p_1)+\lambda_2h'(p_2)\), since the first satisfies both objectives and the second satisfies neither. The \emph{joint component} in \cref{fig:decomposition-stability} (left) is \(\tfrac12 g_+(1,1)\). The balance describes the utility's incentives; training outcomes also depend on the attainable trade-offs and the policy's response (\aref{app:response}).}

\paragraph{What existing updates encourage.}
RLOO and GRPO have \(h'(p)=1\), so \(g_-=\lambda_1-\lambda_2\).
With equal weights, the correct and brief answers receive the same advantage even when accuracy is far below the success rate for brevity.
Unequal weights fix which objective is favored, without adapting that preference as the success rates change.
A falling success rate gives the update no additional incentive to improve that objective, so an objective that falls behind can remain neglected.

\begin{figure}[htbp]
  \centering
  \includegraphics[width=\textwidth]{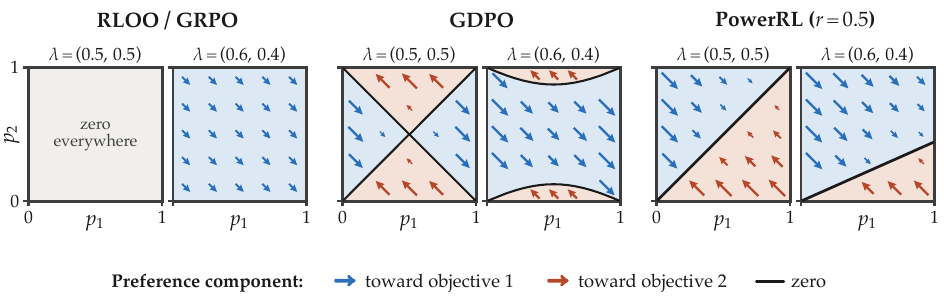}
  \caption{\textbf{Preference at two choices of weights.} At each point $(p_1,p_2)$, we plot the direction of the preference component $g_-$ given by \cref{eq:preference-component}. Arrows indicate which objective an update favors.
Black curves mark balances ($g_-=0$). Under PowerRL the arrows point back toward the balance
from both sides.}
  \label{fig:components}
  \label{fig:preference-components}
\end{figure}

In principle, GDPO~\citep{liu2026gdpo} addresses this issue by making the marginal utility of each objective depend on its success rate. It does so by normalizing each reward separately, giving \(h'(p)=1/\sqrt{p(1-p)}\).
Amplifying rare successes can help an objective that is falling behind.
But this factor also grows when an objective is nearly always satisfied, which can reinforce an existing imbalance.
Indeed, its balances in the region \(p_1+p_2>1\) are unstable (\cref{fig:preference-components}).

\section{PowerRL}
\label{sec:method}

We now introduce the PowerRL objective, which leads to a stable balance defined by the weights, and show how to optimize it using groups of sampled responses (\cref{sec:objective,sec:estimator}).

\subsection{The PowerRL Objective}
\label{sec:restore}
\label{sec:objective}

\Cref{sec:objective-balance} gives our first requirement: the balance should resist deviations (\cref{fig:stability}, right).
We further require that the weights should preserve their relative meaning when attainable performance improves.
If correctness and brevity success rates can both increase by the same factor, the user should not need to retune the weights to express the same preferred ratio.

These requirements uniquely lead to the \textbf{power utilities},
\[
  u_r(p)=
  \begin{cases}
    \dfrac{p^r-1}{r}, & r\ne0,\\[4pt]
    \log p, & r=0.
  \end{cases}
\]

\begin{theorem}[Characterization of power utilities]
\label{thm:power-utilities}
Power utilities with \(r<1\) are the only utilities that satisfy both requirements for every choice of positive weights: their balances are stable, and scaling all success rates by the same factor preserves balance.\footnote{We consider \(\hyperref[eq:direction]{U(p)}=\sum_i\lambda_i h(p_i)\) with \(m\ge2\), where \(h\) is continuously differentiable on \((0,1)\) and \(h'>0\). Uniqueness is up to positive scaling and an additive constant: \(h=a\,u_r+b\), with \(a>0\) and \(b\in\mathbb R\). Scaling is restricted to positive factors that keep the success rates in \((0,1)^m\). The formal statement and its proof are in \aref{app:power-utilities}.}
\end{theorem}
\Needspace{10\baselineskip}
\noindent We therefore choose \(h=u_r\), giving the \emph{PowerRL objective} and its gradient:
\begin{align}
  J_r(\theta;\lambda)
    &= \mathbb E_{x\sim\rho}
       \left[\sum_{i=1}^{m}\lambda_i u_r\bigl(p_i(x)\bigr)\right],
       \label{eq:objective}\\
  \nabla_\theta J_r
    &= \mathbb E_{x\sim\rho}
       \left[\sum_{i=1}^{m}\lambda_i p_i(x)^{r-1}\nabla_\theta p_i(x)\right].
       \label{eq:gradient}
\end{align}
The factor \(p_i^{r-1}\) increases as objective \(i\) becomes less often satisfied, giving its improvement greater emphasis.

For two objectives, equating their marginal values gives the balance
\begin{equation}
  \frac{p_1}{p_2}
    = \left(\frac{\lambda_1}{\lambda_2}\right)^{1/(1-r)}.
  \label{eq:balance}
\end{equation}
Below this ratio, the preference favors objective 1; above it, it favors objective 2, opposing deviations at a fixed total success rate (\cref{fig:components}; see \cref{fig:levels-preference} for additional weights and \cref{sec:exp-maze} for the maze experiment).
With more objectives, the balance is \(p_i\propto\lambda_i^{1/(1-r)}\) (\cref{cor:balance}).

Smaller \(r\) strengthens the emphasis on rare successes.
At the boundary \(r=1\), the objective reduces to weighted reward maximization up to a constant.
For a single objective, \(r=0\) recovers the log-success objective studied in MaxRL~\citep{tajwar2026maxrl}.
We focus on \(r\in[0,1)\) and use \(r=0.5\) in the main experiments, but of course other problem-specific choices could lead to better performance.  

\paragraph{Continuous rewards.}
For a reward \(R_i(x,y)\in[0,1]\), each threshold \(\tau\) defines a binary objective of whether the response reaches at least \(\tau\).
Following this interpretation~\citep{ramasubramanian2026tailrl}, write \(S_i(x,\tau)=\Pr_{y\sim\pi_\theta(\cdot\mid x)}[R_i(x,y)\ge\tau]\).
We apply the same utility\footnote{For \(r>0\), \(u_r(0)\) is defined by continuity. At \(r=0\), we assume the logarithmic objective is finite. The finite-group estimator below remains well defined without this assumption.} to these threshold success rates and integrate:
\begin{equation}
  J_r^{\mathrm{cont}}(\theta;\lambda)
    = \mathbb E_{x\sim\rho}
      \left[\sum_{i=1}^{m}\lambda_i
      \int_0^1 u_r\bigl(S_i(x,\tau)\bigr)\,d\tau\right].
  \label{eq:cont}
\end{equation}
For binary rewards, every threshold \(\tau\in(0,1]\) has the same success probability \(p_i(x)\), recovering Equation~\eqref{eq:objective}.
We next estimate both objectives using a common advantage rule (\cref{sec:estimator}).

\subsection{Estimator and Training Algorithm}
\label{sec:estimator}

The objective in Equation~\eqref{eq:cont} is a nonlinear function of unknown threshold success probabilities.
Following the power-series approach used in MaxRL~\citep{tajwar2026maxrl} and TailRL~\citep{ramasubramanian2026tailrl}, we approximate the power utility by a truncated Taylor expansion.

For groups of \(G\ge2\) responses, we retain the first \(G\) nonconstant terms.\footnote{At a fixed threshold with success probability \(p\), we expand the utility in powers of the failure probability \(1-p\). Its degree-\(G\) truncation has a derivative of degree \(G-1\). The power \((1-p)^k\) is the probability that \(k\) independent responses all fail. Among the other \(G-1\) responses, the fraction of groups of size \(k\) that all fail estimates this power without bias for \(1\le k\le G-1\) (\aref{app:est-binary}).}
This defines a population objective for each group size \(G\).
We construct an unbiased gradient estimator for this objective using \(G\) independent responses per prompt.
The sampling budget therefore determines the population approximation being optimized.
Increasing \(G\) includes higher-order terms, and as \(G\to\infty\), the truncated objective converges to the PowerRL objective of \cref{sec:objective}.
\Cref{alg:powerrl} shows how to use each group to compute advantages and update the policy.

\begin{algorithm}[H]
  \caption{One PowerRL training step for binary or continuous rewards}
  \label{alg:powerrl}
  \begin{algorithmic}[1]
    \State Compute \(w_r(1),\ldots,w_r(G)\) from Equation~\eqref{eq:success-weight}.
    \For{each prompt \(x\) in batch \(\mathcal B\)}
      \State Sample \(G\) independent responses from \(\pi_\theta(\cdot\mid x)\) and evaluate all rewards \(R_{ij}\).
      \For{each objective \(i\)}
        \State Sort the rewards in descending order and set \(R_{i(G+1)}=0\).
        \For{each response \(j\)}
          \State Omit \(j\) from the sorted list to obtain \(z_1\ge\cdots\ge z_{G-1}\); set \(z_G=0\).
          \State \(a_{ij}\gets\sum_{k=\operatorname{rank}_i(j)}^G w_r(k)\bigl(R_{i(k)}-R_{i(k+1)}\bigr)\).
          \State \(b_{ij}\gets\sum_{k=1}^{G-1}\frac{k}{G-1}w_r(k+1)(z_k-z_{k+1})\). \Comment{Leave-one-out baseline}
        \EndFor
      \EndFor
      \State For each \(j\), set \(\bar a_j=\sum_i\lambda_i b_{ij}\) and \(A_j=\sum_i\lambda_i a_{ij}-\bar a_j\). \Comment{Equation~\eqref{eq:advantage-cont}}
      \State \(\hat g(x)\gets G^{-1}\sum_{j=1}^{G}A_j\nabla_\theta\log\pi_\theta(y_j\mid x)\).
    \EndFor
    \State \(\theta\gets\theta+\eta\,|\mathcal B|^{-1}\sum_{x\in\mathcal B}\hat g(x)\).
  \end{algorithmic}
\end{algorithm}

\Needspace{12\baselineskip}
\begin{wrapfigure}[16]{r}{0.38\linewidth}
  \vspace{-\intextsep}
  \centering
  \includegraphics[width=\linewidth]{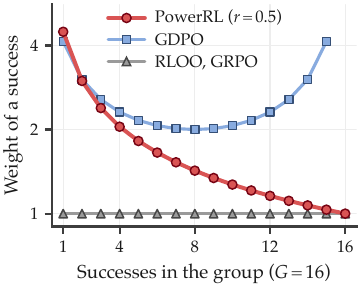}
  \let\normalsize\footnotesize
  \setlength{\abovecaptionskip}{3pt}
  \caption{\textbf{The weight assigned to a successful response.} PowerRL amplifies rare objectives only. RLOO and GRPO weight them equally. GDPO also amplifies a nearly solved objective (\cref{fig:components}).}
  \label{fig:weights}
\end{wrapfigure}
Carrying out this construction gives the following closed-form weights and advantages; \hyperref[app:est-binary]{Appendices~\ref*{app:est-binary}} and~\hyperref[app:est-cont]{\ref*{app:est-cont}} provide the derivation.
Sample \(y_1,\ldots,y_G\sim\pi_\theta(\cdot\mid x)\).
For a threshold reached by \(k\) of these responses, the success weight is
\begin{equation}
  w_r(k)=\frac{G}{k}\prod_{\ell=k+1}^{G}\left(1-\frac{r}{\ell}\right),
  \qquad 1\le k\le G.
  \label{eq:success-weight}
\end{equation}
For \(r<1\), this weight decreases with the number of responses reaching the threshold and equals one when all responses reach it (\cref{fig:weights}).

To integrate the estimator over all thresholds, we only need to sort the sampled rewards.
Write \(R_{ij}=R_i(x,y_j)\in[0,1]\), and let
\[
  R_{i(1)}\ge\cdots\ge R_{i(G)}, \qquad R_{i(G+1)}=0.
\]
Between \(R_{i(k+1)}\) and \(R_{i(k)}\), exactly \(k\) responses reach the threshold, so this interval contributes its width multiplied by \(w_r(k)\).
Each response accumulates the intervals it reaches, giving
\begin{equation}
  A_j=\sum_{i=1}^{m}\lambda_i
        \sum_{k=\operatorname{rank}_i(j)}^{G}
          w_r(k)\bigl(R_{i(k)}-R_{i(k+1)}\bigr)-\bar a_j.
  \label{eq:advantage-cont}
\end{equation}
Here \(\operatorname{rank}_i(j)\) is the position of response \(j\) in the sorted rewards.
The leave-one-out baseline \(\bar a_j\) depends only on the other responses, so its subtraction preserves the expected update.

\paragraph{Preference-conditioned training.}
The balance defined by Equation~\eqref{eq:balance} moves continuously as the weights change, making PowerRL particularly well suited to training one policy for multiple preferences. Following work on preference-conditioned policies~\citep{abels2019dynamic,yang2019generalized,reymond2022pcn,yang2024ric,guo2024cpo,wang2024dpa}, we train one policy across a set of preference levels \(\Lambda\).
Each prompt specifies a level \(\lambda\in\Lambda\). \Cref{alg:powerrl} samples all \(G\) responses from \(\pi_\theta(\cdot\mid x,\lambda)\) and uses the same weights \(\lambda\) in Equation~\eqref{eq:advantage-cont}.
Training averages the objective equally over levels. At inference, the user selects a level in the prompt.

\section{Experiments}
\label{sec:experiments}

We first test two requirements for learning with multiple objectives. When objectives conflict, the weights should select the trade-off; when both objectives are attainable, training should reliably learn both. We examine these cases in maze navigation and GSM8K, then apply the same algorithm to reasoning effort control, code debugging, and agentic search with continuous rewards. We use \(r=0.5\) in the main comparisons.

\subsection{Controlled Experiments}

\subsubsection{Controlling Unavoidable Conflicts}
\label{sec:exp-maze}

\begin{figure}[!htbp]
  \centering
  \includegraphics[width=0.806\textwidth]{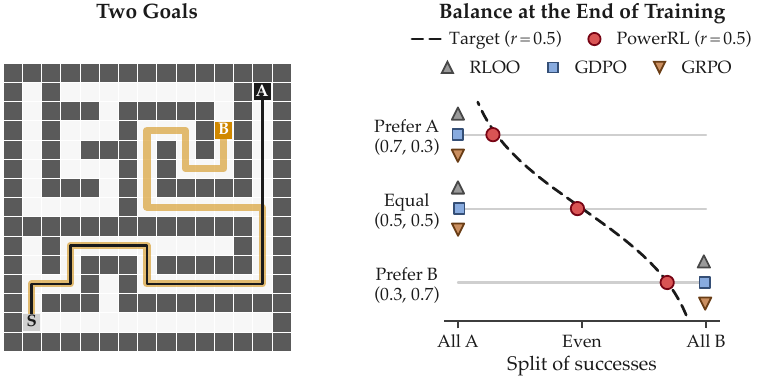}
  \caption{\textbf{Controlling an unavoidable conflict.} Visiting both goals takes 32 moves in the example maze, and the agent has only 26. Each row is one weighting \((\lambda_A,\lambda_B)\), and markers show how the successful episodes split between the goals. The dashed curve gives the reference share of A, \(\lambda_A^2/(\lambda_A^2+\lambda_B^2)\), at \(r=0.5\) (Equation~\eqref{eq:balance}).}
  \label{fig:maze-exclusive}
\end{figure}

We train a small transformer to navigate mazes with two goals, A and B, and a separate binary reward for reaching each. In the mazes shown in \cref{fig:maze-exclusive}, the agent has enough moves to reach either goal, but too few to visit both in one episode. We vary the reward weights and measure the percentage of successful episodes in which the agent reaches A.

Across all three weightings, PowerRL's final success rate on each goal is within three percentage points of the allocation predicted by Equation~\eqref{eq:balance} (\cref{fig:maze-exclusive}). For example, giving A seven tenths of the weight predicts that \(84.5\%\) of successful episodes will end at A. The observed share is \(85.9\%\). RLOO, GDPO and GRPO instead choose one goal almost exclusively. At equal weights, all three baselines almost always reach A, the goal the initial policy already favors, while PowerRL reaches A in \(51\%\) of all episodes and B in \(48\%\). \aref{app:maze} gives the setup and ablations, and \cref{fig:conflict} shows the trajectories across all four conflict levels.

\subsubsection{Reliably Learning Both Objectives}
\label{sec:exp-gsm8k}

On GSM8K, an answer can be both correct and short. We ask whether training reliably learns both objectives when the weights are held fixed. We train Qwen3-0.6B-Base~\citep{yang2025qwen3} on GSM8K~\citep{cobbe2021gsm8k} with binary rewards for a correct final answer and for a response of at most 120 tokens. Each policy is conditioned on five brevity weights, \(\lambda_{\mathrm{short}}\in\{0.1,0.3,0.5,0.7,0.9\}\), with \(\lambda_{\mathrm{correct}}=1-\lambda_{\mathrm{short}}\). We repeat training with five seeds per method and measure \emph{joint success}, the fraction of test responses satisfying both rewards.

\begin{figure}[!htbp]
  \centering
  \includegraphics[width=\textwidth]{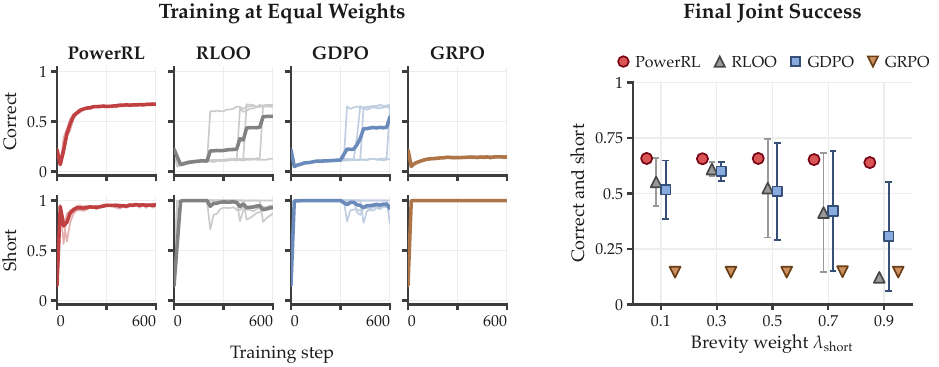}
  \caption{\textbf{Reliably learning both objectives.} The left panels show correctness and brevity at equal weights. Thin lines show the five seeds and thick lines show their mean. The right panel shows final joint success at each brevity weight. Markers and bars show the mean and one standard deviation across seeds (\cref{tab:front-metrics,tab:front-metrics-sum}).}
  \label{fig:gsm8k-reliability}
\end{figure}

\Needspace{2\baselineskip}
At equal weights, PowerRL repeatedly learns to give answers that are both correct and short. Across five seeds, joint success averages \(66\%\) with a standard deviation of one percentage point. RLOO and GDPO average \(52\%\) and \(51\%\), each with a standard deviation of 22 points (\cref{fig:gsm8k-reliability}, right). Changing only the seed can leave either baseline with a model that gives short answers but rarely gets them right. For example, all five RLOO runs usually meet the length limit, yet final accuracy ranges from about \(13\%\) to \(67\%\) (\cref{fig:gsm8k-reliability}, left). GRPO consistently gives short answers but achieves only \(15\%\) mean joint success, with a standard deviation of one point.

Across all five preferences, PowerRL's mean joint success stays between \(64\%\) and \(66\%\), with a standard deviation of at most one percentage point (\cref{fig:gsm8k-reliability}, right). \aref{app:exp-gsm8k} reports the full preference and exponent sweeps.

\subsection{Applications}

We now apply PowerRL to reasoning effort control, code debugging, and agentic search. In each application, we train one policy across five preferences in a single RL stage, using the same update and \(r=0.5\). We compare with GDPO~\citep{liu2026gdpo}, a leading general-purpose method for multi-objective RL, and with methods designed specifically for each setting: ORBIT~\citep{liang2026orbit}, a state-of-the-art method for reasoning effort control, PreciseCoder~\citep{zhan2026precisecoder} for code debugging, and AnySearch~\citep{sun2026anysearch} for agentic search. GDPO uses the same model, data, rewards, and preference levels as PowerRL. PowerRL achieves the largest Pareto hypervolume among the evaluated methods on all seven application benchmarks (\cref{tab:effort-hv,tab:pdb-hv,tab:search-hv}).

\subsubsection{Reasoning Effort Control}
\label{sec:exp-effort}

We ask whether one policy can learn a range of accuracy--length trade-offs~\citep{openai2025o3mini,aggarwal2025l1} in a single RL stage. ORBIT trains four reasoning modes in separate RL stages and distills them into one model~\citep{liang2026orbit,xiaomi2026mimov2flash}. We also train GDPO~\citep{liu2026gdpo} with the same rewards and training settings as PowerRL.

Following ORBIT, we train DeepSeek-R1-Distill-Qwen-1.5B~\citep{guo2025deepseekr1} on DAPO-Math-17k~\citep{yu2025dapo}. We use a binary reward for a correct final answer and a continuous length reward that decreases linearly from one to zero at the 16K-token training limit. One policy is conditioned on five length weights, \(\lambda_{\mathrm{length}}\in\{0,0.2,0.4,0.6,0.8\}\), with \(\lambda_{\mathrm{correct}}=1-\lambda_{\mathrm{length}}\) (\cref{sec:estimator}). We evaluate accuracy and mean output tokens on AIME 2024, AIME 2025, and MMLU-Pro~\citep{wang2024mmlupro} (\aref{app:params-effort}).

\begin{figure}[!htb]
  \centering
  \includegraphics[width=\textwidth]{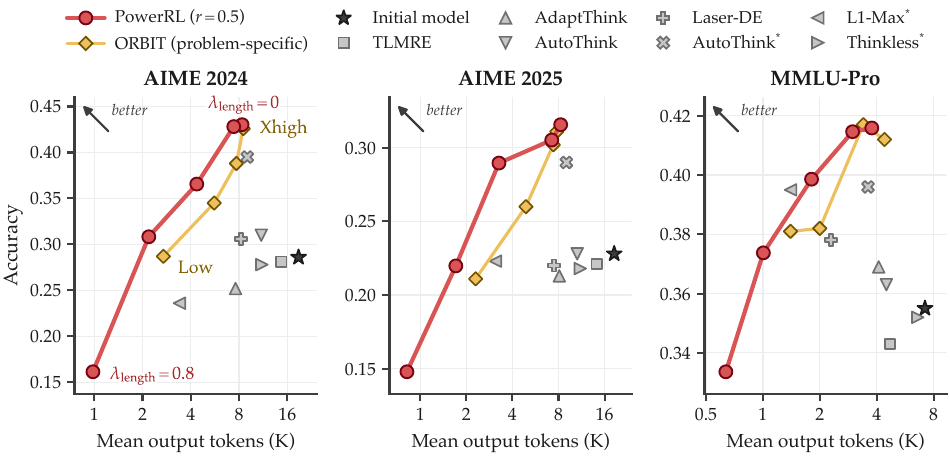}
  \caption{\textbf{Reasoning effort control.} Accuracy versus mean output tokens on AIME 2024, AIME 2025, and MMLU-Pro. Each PowerRL point is one preference level of the same policy. Methods marked with $*$ start from the stronger DeepScaleR-1.5B~\citep{luo2025deepscaler}, and all others start from DeepSeek-R1-Distill-Qwen-1.5B.}
  \label{fig:effort}
\end{figure}

\Needspace{2\baselineskip}
On AIME 2025, a single PowerRL training stage gives higher accuracy with about \(33\%\) fewer tokens than ORBIT's Mid mode (\cref{fig:effort}). At the middle weight (\(\lambda_{\mathrm{length}}=0.4\)), PowerRL reaches \(29.0\%\) accuracy with 3,300 tokens per response, versus \(26.0\%\) with 4,900 for ORBIT (\cref{tab:effort-levels}). The same PowerRL setting also improves accuracy while shortening responses on AIME 2024 and MMLU-Pro. The same policy also lets users select how much to spend on a response. Its longest setting averages six to ten times as many tokens as its shortest, depending on the benchmark (\aref{app:effort-hv}).

Under the same training recipe, GDPO collapses to nearly empty responses at all five preference levels. Mean response length falls to a single token within 130 steps (\cref{fig:train-effort}), and accuracy on both AIME benchmarks falls to zero (\aref{app:effort-curves}).

\subsubsection{Precise Code Debugging}
\label{sec:exp-pdb}

We next study how a language model edits code to fix a bug. A patch can pass every test and still change lines that the bug fix did not require. We call the fraction of edited lines judged necessary for the fix its \emph{edit precision}. We ask whether giving edit precision more weight produces more focused patches and how often those patches still pass every test. We then test whether the same control carries over from single-line bugs to more complex repairs.

We train Qwen3.5-9B~\citep{qwen2026qwen35} on single-line bugs from the Precise Debugging Benchmark (PDB)~\citep{zhu2026pdb}, with a binary reward for passing all tests and a continuous reward for the fraction of edited lines judged necessary. The policy is conditioned on five weightings of these rewards. We compare with the general-purpose method GDPO on the same rewards, and with PreciseCoder~\citep{zhan2026precisecoder}, which is designed for this task and uses an edit F1 reward. All three methods use the same model, data, and preference-conditioned training setup (\aref{app:params-pdb}).

\begin{figure}[!htb]
  \centering
  \includegraphics[width=0.95\textwidth]{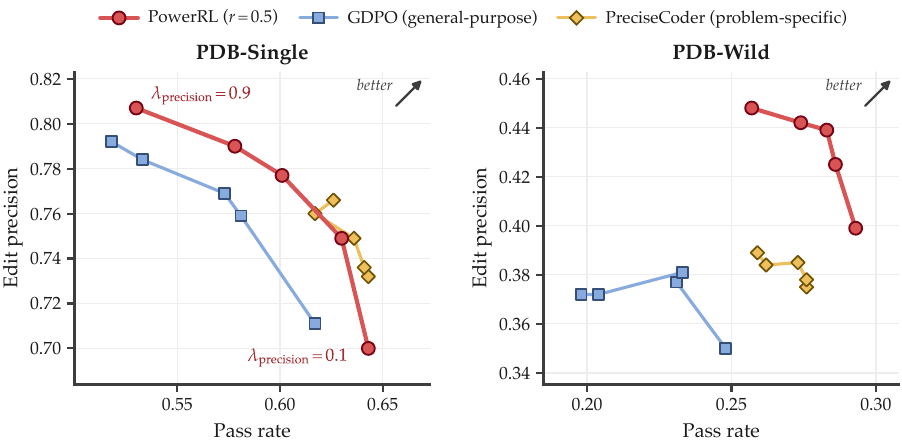}
  \caption{\textbf{Precise code debugging.} Edit precision versus pass rate on held-out PDB-Single bugs (left) and PDB-Wild (right). Each point corresponds to one preference level.}
  \label{fig:pdb}
\end{figure}

Training on single-line bugs is enough for PowerRL to improve both pass rate and edit precision on PDB-Wild's multi-line and repository-level bugs. Even at its lowest precision weight, PowerRL passes \(29.3\%\) of tasks with \(39.9\%\) edit precision. Both values exceed those of every tested GDPO and PreciseCoder setting (\cref{fig:pdb}, right).

Increasing the precision weight to \(0.9\) raises edit precision to \(44.8\%\), versus PreciseCoder's \(38.9\%\) at almost the same pass rate (\(25.7\%\) and \(25.9\%\), respectively).

On held-out single-line bugs, increasing the precision weight from \(0.1\) to \(0.9\) raises edit precision from \(70\%\) to \(81\%\) as the pass rate falls from \(64\%\) to \(53\%\) (\cref{fig:pdb}, left). The user can therefore select more focused edits on both kinds of bugs with the same policy. \Cref{tab:pdb-levels} reports all preference settings, and \aref{app:pdb-levels} gives the hypervolumes and F1 results.

\subsubsection{Cost-Aware Search Agent}
\label{sec:exp-search}

An agent can answer some questions directly. Others require connecting facts: a first search might identify the person the question refers to, and a second might uncover the detail needed to answer it correctly. We ask whether a user can steer the same agent to gather more evidence when accuracy matters most and to use fewer searches when cost matters more.

We train Qwen3.5-4B~\citep{qwen2026qwen35} to answer questions from HotpotQA~\citep{yang2018hotpotqa} and MuSiQue~\citep{trivedi2022musique} with access to a retriever. We reward exact-match accuracy and answering with fewer searches: the search-cost reward decreases by \(1/8\) per search, down to zero. The policy is conditioned on five weightings of these rewards and trained in one RL stage. We compare with the general-purpose method GDPO on the same rewards, and with AnySearch~\citep{sun2026anysearch}, which uses explicit search budgets and two training stages. We also include Search-R1~\citep{jin2025searchr1}, trained on exact match alone. All methods use the same model, training data, and retriever (\aref{app:params-search}).

\Needspace{2\baselineskip}

\begin{figure}[!htb]
  \centering
  \includegraphics[width=0.95\textwidth]{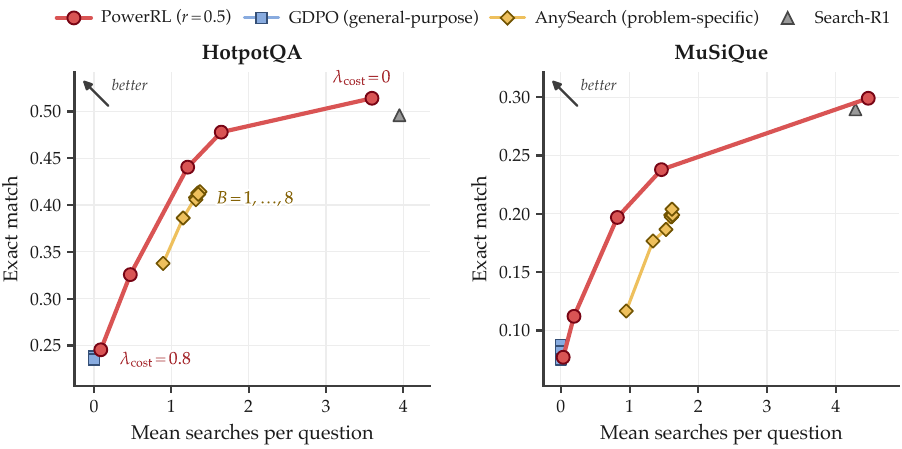}
  \caption{\textbf{Cost-aware search agent.} Exact-match accuracy versus mean searches per question on HotpotQA and MuSiQue. PowerRL and GDPO vary the cost weight, AnySearch varies the search budget, and Search-R1 uses a single accuracy objective.}
  \label{fig:search}
\end{figure}

On both benchmarks, PowerRL exceeds AnySearch's best exact-match accuracy while making fewer searches per question (\cref{fig:search}). On HotpotQA, PowerRL reaches \(44.1\%\) with 1.21 searches on average, compared with AnySearch's \(41.4\%\) with 1.37. On MuSiQue, PowerRL reaches \(23.8\%\) with 1.46 searches, compared with \(20.4\%\) with 1.62.

The search limit stays fixed at eight per question. Changing only the cost weight from \(0.8\) to zero moves the same PowerRL agent from 0.09 to 3.60 searches per question on HotpotQA and from 0.03 to 4.47 on MuSiQue. HotpotQA exact match more than doubles, from \(24.5\%\) to \(51.4\%\), exceeding Search-R1's \(49.6\%\) with fewer searches (3.60 versus 3.95). GDPO learns to stop searching at every preference level, even when the cost weight is zero (\cref{fig:train-search}). \aref{app:search-levels} reports the full results.

\section{Related Work}
\label{sec:related}

\paragraph{Multi-objective reinforcement learning.}
Multi-objective reinforcement learning studies policies under vector-valued rewards~\citep{roijers2013survey,hayes2022practical}. For language models, the rewards are usually combined by a weighted sum, and GDPO~\citep{liu2026gdpo} and MO-GRPO~\citep{ichihara2026mogrpo} normalize each reward within the group before summing them (\cref{sec:objective-balance}). A weighted sum reaches only the convex part of the Pareto front~\citep{das1997closer,vamplew2008limitations}. Nonlinear scalarizations address this limitation, including fair welfare functions~\citep{siddique2020fair,fan2023welfare}, general concave utilities~\citep{zhang2020variational,reymond2023actorcritic} and power means of the returns~\citep{cousins2021axiomatic,kim2025portfolios}. The PowerRL objective has the same form as the $\alpha$-fair family from network resource allocation~\citep{kelly1998rate,mo2000fair}. A concave scalarization makes the plug-in policy gradient biased, which \citet{ganesh2026bias} control with multi-level Monte Carlo, whereas our closed-form group estimator avoids the plug-in (\cref{sec:estimator}).

\paragraph{Preference-conditioned policies.}
A single network conditioned on the preference can cover the whole front instead of one policy per weight vector~\citep{abels2019dynamic,yang2019generalized,reymond2022pcn}. For language models, Rewarded Soups~\citep{rame2023rewarded} interpolates the weights of models fine-tuned on single rewards, MODPO~\citep{zhou2024modpo} extends direct preference optimization to weighted objectives, and several methods state the preference in the prompt of a single model~\citep{yang2024ric,guo2024cpo,wang2024dpa}. These methods mostly rely on supervised or preference-based fine-tuning. We study on-policy reinforcement learning with verifiable rewards, where the gradient estimator determines which trade-offs the conditioned policy can reach.

\paragraph{Likelihood and pass@$k$ objectives.}
For a single objective, several works optimize a concave function of the success probability. MaxRL~\citep{tajwar2026maxrl} maximizes the log-likelihood of success, and TailRL~\citep{ramasubramanian2026tailrl} extends it to continuous rewards. Other works optimize pass@$k$ and best-of-$N$ performance directly~\citep{walder2025passk,tang2025inference,chow2025inference}. Power functions of the success probability, which coincide with the PowerRL objective in the single-objective setting, have been used to interpolate between expected reward and maximum likelihood~\citep{lin2026tsallis,zheng2026rl2ml} and to give difficult prompts more weight and more samples~\citep{xiong2026reinforceada}. These works choose the power family for how it weights prompts of different difficulty. We instead arrive at it from two requirements on the balance between objectives (\cref{thm:power-utilities}), where the curvature determines how reward weights translate into outcomes.

\paragraph{Task-specific preference control methods.}
Preference control has mostly been addressed one task at a time, with a reward, conditioning scheme or curriculum designed for each task. This includes the control of reasoning length~\citep{aggarwal2025l1,hou2025thinkprune,xu2025elastic,arora2025efficient,liang2026orbit}, edit-level rewards for code repair~\citep{zhan2026precisecoder}, and rewards for using fewer searches in search agents~\citep{wang2025otc,sun2026anysearch}. PowerRL uses the same objective and estimator in all of these settings.

\section{Conclusion}
\label{sec:conclusion}

The trade-off reached by RL can reflect the incentives of the update as well as conflict between objectives. A model may neglect one objective even when both are attainable, or fail to follow the requested preference when they conflict. PowerRL addresses this by making an objective increasingly worth improving as it becomes less satisfied, with the weights specifying a preferred relative balance. Across reasoning effort control, code debugging, and agentic search, the same update learns multiple preferences in one policy per task and improves on both GDPO and methods designed for each setting. Choosing reward weights is therefore only part of objective design: we must also decide how the value of improving each objective changes with its current performance.

\section*{Acknowledgements}

We acknowledge support from Impossible Inc, Amazon AGI, and Jane Street. This work used the DeltaAI resource at the National Center for Supercomputing Applications~\citep{bode2025deltaai} through allocations CIS251389 and CIS260480 from the ACCESS program~\citep{boerner2023access}. DeltaAI is supported by the National Science Foundation (award OAC 2320345) and the State of Illinois, and ACCESS is supported by National Science Foundation grants \#2138259, \#2138286, \#2138307, \#2137603, and \#2138296. FT gratefully acknowledges the support from Qualcomm Innovation Fellowship and Bosch Research.

\newpage
\bibliography{references}

\newpage
\appendix
\noindent{\Huge\bfseries Appendix}\par\vspace{1.2em}
\startcontents[appendix]
\printcontents[appendix]{}{1}{\setcounter{tocdepth}{2}}
\newpage
\newcommand{\gsmDetailsInAppendix}{}
\input{appendix.tex}

\end{document}

%% file: math_commands.tex
\usepackage{amsmath,amsfonts,bm}

\def\eqref#1{equation~\ref{#1}}

\def\1{\bm{1}}

\DeclareMathAlphabet{\mathsfit}{\encodingdefault}{\sfdefault}{m}{sl}
\SetMathAlphabet{\mathsfit}{bold}{\encodingdefault}{\sfdefault}{bx}{n}

%% file: arxiv_style.tex
\arxiv{
\usepackage[a4paper, margin=2.5cm]{geometry}
\PassOptionsToPackage{hypertexnames=false}{hyperref}
\usepackage[dvipsnames]{xcolor}
\usepackage[colorlinks]{hyperref}
\hypersetup{
    citecolor=[RGB]{50,100,170},
    linkcolor=[RGB]{50,100,170},
    urlcolor=[RGB]{255,102,178}}
\usepackage{fancyhdr}
}

\arxiv{
\newcommand{\toptitlebar}{%
  {\color{black}\hrule height 1pt}%
  \vskip 0.25in%
}
}

\makeatletter
\arxiv{
\renewcommand{\maketitle}{%
  \begingroup
  \renewcommand{\thefootnote}{}%
  \begin{center}%
    \makebox[\textwidth][l]{\includegraphics[width=0.42\textwidth]{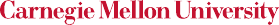}}\par
    \vskip 0.1in%
    \toptitlebar
    \vskip 0.1in%
    {\LARGE\bfseries \@title \par}%
    \vskip 0.3in%
    {\normalsize \@author \par}%
  \end{center}%
  \@thanks
  \endgroup
  \setcounter{footnote}{0}%
  \global\let\@thanks\@empty
  \par
  \vskip 0.3in%
}

\renewcommand\section{\@startsection {section}{1}{\z@}{-2.0ex plus
    -0.5ex minus -.2ex}{1.5ex plus 0.3ex minus .2ex}{\large\bfseries\raggedright}}
\renewcommand\subsection{\@startsection{subsection}{2}{\z@}{-1.8ex plus
    -0.5ex minus -.2ex}{0.8ex plus .2ex}{\normalsize\bfseries\raggedright}}
\renewcommand\subsubsection{\@startsection{subsubsection}{3}{\z@}{-1.5ex plus
   -0.5ex minus -.2ex}{0.5ex plus .2ex}{\normalsize\bfseries\raggedright}}

\renewenvironment{abstract}%
  {\centerline{\large\bfseries Abstract}%
   \begin{list}{}%
      {\setlength{\rightmargin}{0.6cm}%
       \setlength{\leftmargin}{0.6cm}}%
    \item[]\ignorespaces}%
  {\unskip\end{list}}

\setlength{\parindent}{2em}
\setlength{\parskip}{0.4em}
}
\makeatother

\iclr{
\usepackage[colorlinks=true, linkcolor=blue!70!black, citecolor=blue!70!black,urlcolor=blue!70!black,breaklinks=true]{hyperref}
\PassOptionsToPackage{dvipsnames}{xcolor} 
}

\usepackage{microtype}
\usepackage{hhline}

\makeatletter
\newcommand{\neutralize}[1]{\expandafter\let\csname c@#1\endcsname\count@}
\makeatother

\usepackage{algorithm}

\arxiv{
\usepackage{natbib}
\bibliographystyle{plainnat}
\bibpunct{(}{)}{;}{a}{,}{,}
}

\usepackage{amsthm}
\usepackage{mathtools}
\usepackage{amsmath}
\usepackage{bbm}
\usepackage{amsfonts}
\usepackage{amssymb}

\usepackage{xpatch}
\usepackage[nameinlink,capitalize]{cleveref}

\theoremstyle{plain}
\newtheorem{theorem}{Theorem}
\newtheorem{lemma}[theorem]{Lemma}
\newtheorem{assumption}[theorem]{Assumption}
\newtheorem{condition}[theorem]{Condition}

\AtBeginEnvironment{example}{\pushQED{\qed}}
\AtEndEnvironment{example}{\popQED}
\newtheorem{proposition}[theorem]{Proposition}

\newtheorem{corollary}[theorem]{Corollary}
\theoremstyle{definition}

\AtBeginEnvironment{lemma}{\crefalias{theorem}{lemma}}
\AtBeginEnvironment{assumption}{\crefalias{theorem}{assumption}}
\AtBeginEnvironment{condition}{\crefalias{theorem}{condition}}
\AtBeginEnvironment{example}{\crefalias{theorem}{example}}
\AtBeginEnvironment{proposition}{\crefalias{theorem}{proposition}}
\AtBeginEnvironment{fact}{\crefalias{theorem}{fact}}
\AtBeginEnvironment{corollary}{\crefalias{theorem}{corollary}}
\AtBeginEnvironment{remark}{\crefalias{theorem}{remark}}

\theoremstyle{definition}

\theoremstyle{plain}
\newtheorem{definition}{Definition}[section]

\xpatchcmd{\proof}{\itshape}{\normalfont\proofnameformat}{}{}
\newcommand{\proofnameformat}{\bfseries}

\renewcommand{\eqref}[1]{\texorpdfstring{\hyperref[#1]{(\ref*{#1})}}{(\ref*{#1})}}

\crefformat{equation}{#2Eq. (#1)#3}
\Crefformat{equation}{#2Eq. (#1)#3}

\Crefformat{figure}{#2Figure #1#3}
\Crefname{assumption}{Assumption}{Assumptions}
\Crefformat{assumption}{#2Assumption #1#3}
\Crefname{subsubsection}{Section}{Sections}
\crefformat{subsubsection}{#2Section #1#3}
\Crefformat{subsubsection}{#2Section #1#3}
\Crefname{alg}{Alg.}{Algs.}

\newcommand{\aref}[1]{\texorpdfstring{\hyperref[#1]{Appendix
      \ref*{#1}}}{Appendix \ref*{#1}}}

\usepackage{crossreftools}
\usepackage{xparse}

\ExplSyntaxOn
\DeclareDocumentCommand{\XDeclarePairedDelimiter}{mm}
 {
  \__egreg_delimiter_clear_keys:
  \keys_set:nn { egreg/delimiters } { #2 }
  \use:x
   {
    \exp_not:n {\NewDocumentCommand{#1}{sO{}m} }
     {
      \exp_not:n { \IfBooleanTF{##1} }
       {
        \exp_not:N \egreg_paired_delimiter_expand:nnnn
         { \exp_not:V \l_egreg_delimiter_left_tl }
         { \exp_not:V \l_egreg_delimiter_right_tl }
         { \exp_not:n { ##3 } }
         { \exp_not:V \l_egreg_delimiter_subscript_tl }
       }
       {
        \exp_not:N \egreg_paired_delimiter_fixed:nnnnn 
         { \exp_not:n { ##2 } }
         { \exp_not:V \l_egreg_delimiter_left_tl }
         { \exp_not:V \l_egreg_delimiter_right_tl }
         { \exp_not:n { ##3 } }
         { \exp_not:V \l_egreg_delimiter_subscript_tl }
       }
     }
   }
 }

\keys_define:nn { egreg/delimiters }
 {
  left      .tl_set:N = \l_egreg_delimiter_left_tl,
  right     .tl_set:N = \l_egreg_delimiter_right_tl,
  subscript .tl_set:N = \l_egreg_delimiter_subscript_tl,
 }

\cs_new_protected:Npn \__egreg_delimiter_clear_keys:
 {
  \keys_set:nn { egreg/delimiters } { left=.,right=.,subscript={} }
 }

\cs_new_protected:Npn \egreg_paired_delimiter_expand:nnnn #1 #2 #3 #4
 {%
  \mathopen{}
  \mathclose\c_group_begin_token
   \left#1
   #3
   \group_insert_after:N \c_group_end_token
   \right#2
   \tl_if_empty:nF {#4} { \c_math_subscript_token {#4} }
 }
\cs_new_protected:Npn \egreg_paired_delimiter_fixed:nnnnn #1 #2 #3 #4 #5
 {
  \mathopen{#1#2}#4\mathclose{#1#3}
  \tl_if_empty:nF {#5} { \c_math_subscript_token {#5} }
 }
\ExplSyntaxOff

\XDeclarePairedDelimiter{\supnorm}{
  left=\lVert,
  right=\rVert,
  subscript=\infty
  }

%% file: appendix.tex
\section{Theory}
\label{app:estimator}

This section derives the implicit utilities of \cref{sec:implicit} (\cref{app:implicit}), derives the joint and preference components
(\cref{app:shaping}), characterizes the power utilities (\cref{app:power-utilities}), relates them to the training dynamics (\cref{app:response}), and proves the claims about the estimator in \cref{sec:estimator}
(\cref{app:est-binary,app:est-cont}).
The group holds $G\ge2$ rollouts $Y_1,\dots,Y_G$ drawn independently from $\pi_\theta$, with scores
$\psi_j=\nabla_\theta\log\pi_\theta(Y_j)$, so that $\mathbb{E}[\psi_j]=0$ and
$\nabla_\theta\mathbb{E}[f(Y_j)]=\mathbb{E}[f(Y_j)\,\psi_j]$ for any reward $f$.
An advantage $A_j$ gives the update direction $\sum_jA_j\psi_j$ (\cref{alg:powerrl}).

\subsection{Implicit Utilities of Group-Based Estimators}
\label{app:implicit}

This section derives the factors $h'$ of \cref{tab:implicit}: in a large group, the expected update of each estimator of \cref{sec:implicit} weights the gradient $\nabla_\theta p_i$ of objective $i$ by $\lambda_i\,h'(p_i)$. We first derive the factors, then give the utilities that they integrate to, and finally discuss GRPO and groups of finite size.

\begin{table}[H]
  \centering
  \small
  \caption{Factor $h'(p)$ induced by each estimator, with its shape and its limits for rare ($p\to0$) and nearly solved ($p\to1$) objectives.}
  \label{tab:implicit}
  \begin{tabular}{llccc}
    \toprule
    Method & $h'(p)$ & Shape & $p\to0$ & $p\to1$ \\
    \midrule
    RLOO, GRPO & $1$ & Constant & $1$ & $1$ \\
    GDPO & $1/\sqrt{p(1-p)}$ & Symmetric U-shape & $\infty$ & $\infty$ \\
    PowerRL ($r<1$) & $p^{\,r-1}$ & Strictly decreasing & $\infty$ & $1$ \\
    \quad $r=0.5$ & $1/\sqrt{p}$ & Strictly decreasing & $\infty$ & $1$ \\
    \bottomrule
  \end{tabular}
\end{table}

\paragraph{Setting.}
Fix a prompt with $m$ binary rewards $R_i(y)\in\{0,1\}$ and success rates $p_i\in(0,1)$. Write
$R_{ij}=R_i(Y_j)$ for the reward of rollout $j$ on objective $i$ and $R^{\lambda}_j=\sum_i\lambda_iR_{ij}$ for its weighted
reward. The set of responses is finite, so the score is bounded. Let $\Delta_G=\frac1G\sum_jA_j\psi_j$ be the
group-averaged update in \cref{alg:powerrl}.

\paragraph{From advantages to factors.}
RLOO, GRPO and GDPO all subtract a group mean from the rewards of a rollout, and GRPO and GDPO also divide by a
group standard deviation:
\begin{center}
\small
\begin{tabular}{llp{0.46\textwidth}}
  \toprule
  Method & Advantage of rollout $j$ & Group statistics \\
  \midrule
  RLOO & $R^{\lambda}_j-\bar R^{\lambda}_{-j}$ & $\bar R^{\lambda}_{-j}$: mean of the weighted rewards of the other $G-1$ rollouts \\[2pt]
  GRPO & $(R^{\lambda}_j-\bar R^{\lambda})/\hat s$ & $\bar R^{\lambda}$, $\hat s$: mean and standard deviation of the weighted rewards in the group \\[2pt]
  GDPO & $\sum_i\lambda_i\,(R_{ij}-\bar R_i)/\hat s_i$ & $\bar R_i$, $\hat s_i$: mean and standard deviation of the rewards of objective $i$ in the group \\
  \bottomrule
\end{tabular}
\end{center}
An advantage whose standard deviation is zero is set to zero.

In a large group these statistics take their values under the policy: $\bar R^{\lambda}$ and $\bar R^{\lambda}_{-j}$ converge to
$\sum_i\lambda_ip_i$, $\hat s$ to $\sigma$ with
$\sigma^2=\mathrm{Var}_{y\sim\pi_\theta}\big(\sum_i\lambda_iR_i(y)\big)$, $\bar R_i$ to $p_i$ and $\hat s_i$ to
$\sqrt{p_i(1-p_i)}$. The advantage of a response $y$ then takes the same form for all three methods,
\begin{equation}
  A(y)=\sum_{i=1}^m g_i\,\big(R_i(y)-p_i\big),
  \label{eq:limit-adv}
\end{equation}
with one coefficient per objective: $g_i=\lambda_i$ for RLOO, $g_i=\lambda_i/\sigma$ for GRPO and
$g_i=\lambda_i/\sqrt{p_i(1-p_i)}$ for GDPO. The score identities give
$\mathbb{E}[(R_i(y)-p_i)\,\psi(y)]=\nabla_\theta p_i$, so the expected update per rollout is
$\mathbb{E}[A(y)\,\psi(y)]=\sum_ig_i\,\nabla_\theta p_i$. As $G\to\infty$, the expected update of each method on
the prompt therefore converges to
\[
  \mathbb{E}[\Delta_G]\ \longrightarrow\ \sum_{i=1}^m g_i\,\nabla_\theta p_i
  =\sum_{i=1}^m\lambda_i\,h'(p_i)\,\nabla_\theta p_i ,
\]
with $h'(p)=1$ for RLOO and $h'(p)=1/\sqrt{p(1-p)}$ for GDPO. The limit of GRPO is that of RLOO divided by
$\sigma$, which requires $\sigma>0$ and is shared by all objectives of the prompt, so \cref{tab:implicit} lists
$h'=1$ for GRPO as well.

For RLOO the statement is an equality at every $G$: the mean subtracted from rollout $j$ is computed from the
other rollouts, which are independent of $Y_j$, so its product with $\psi_j$ has expectation zero. For GRPO and
GDPO, the rollouts of a group are exchangeable, so $\mathbb{E}[\Delta_G]=\mathbb{E}[A_j\psi_j]$ for any $j$, and
the group statistics converge by the law of large numbers. The limit can be taken inside the expectation because
the normalized advantages of a group have mean square at most one at every $G$ and the score is bounded.

The factor of PowerRL comes from its objective: the gradient \eqref{eq:gradient} has the factor $p^{\,r-1}$, and
the expected update of the PowerRL estimator is the order-$G$ truncation of this gradient (\cref{prop:loo}),
which converges to it (\cref{app:est-trunc}).

\paragraph{Each factor integrates to a utility.}
The factors above are what justifies calling $h$ an implicit utility in \cref{sec:implicit}: for RLOO, GDPO and
PowerRL the factor of objective $i$ depends on $p_i$ alone, so the expected update is the gradient of a function
of the success rates. Let $h$ be an antiderivative of $h'$ and $U(p)=\sum_i\lambda_ih(p_i)$. By the chain rule
$\sum_i\lambda_i\,h'(p_i)\,\nabla_\theta p_i=\nabla_\theta\,U(p_1,\dots,p_m)$, so the update on every prompt
ascends $U$. The utilities are
\[
  h(p)=p\ \ \text{(RLOO and GRPO)},
  \quad
  h(p)=2\arcsin\sqrt p\ \ \text{(GDPO)},
  \quad
  h(p)=\frac{p^{\,r}-1}{r}\ \ \text{(PowerRL)}.
\]
The last is the utility $u_r$ of \eqref{eq:objective}, whose limit at $r=0$ is $\log p$.
For a binary objective, MaxRL~\citep{tajwar2026maxrl} averages the scores of successful rollouts.
In the large-group limit this gives $\mathbb{E}[\psi_j\mid R_{ij}=1]=\nabla_\theta p_i/p_i$,
so applying MaxRL to each objective separately gives the coefficient $\lambda_i/p_i$.
The first utility is linear and the power utility is strictly concave for $r<1$. The utility of GDPO is
concave for $p<\tfrac12$ and convex for $p>\tfrac12$, since its factor $1/\sqrt{p(1-p)}$ decreases up to
$p=\tfrac12$ and increases afterwards. This is the shape behind \cref{cor:balance}(ii).

\paragraph{GRPO shares the factor of RLOO.}
\Cref{tab:implicit} lists the factor $h'=1$ of RLOO for GRPO, although GRPO also divides the advantage by the
standard deviation of the group. The reason is that its coefficients $g_i=\lambda_i/\sigma$ are those of RLOO
divided by one positive number. The two methods therefore give the objectives of a prompt the same relative
coefficients, and the preference component of GRPO has the sign of $\lambda_1-\lambda_2$ at every policy
(\cref{cor:balance}(i)). The factor $1/\sigma$ changes from prompt to prompt, so the two methods weight the prompts of a batch
differently. It cannot be absorbed into $h$, since
$\sigma$ depends on how often the objectives succeed together, which the success rates do not determine.

\paragraph{Factors at a finite group size.}
The factors of \cref{tab:implicit} are large-group limits. At a finite $G$ they change as follows.

\emph{RLOO and PowerRL.} The factor of RLOO is exact and the factor of PowerRL is the truncated
series $\sum_{k<G}c_k\,(1-p)^k$ of \cref{app:est-trunc}, which is decreasing in $p$ and finite at $p=0$. Its value
at $p=0$ is $\Gamma(G+1-r)/(\Gamma(G)\,\Gamma(2-r))$, which bounds the ratio between the factors of two
objectives. When the ratio of two weights exceeds this bound, the sign of the preference component does not
change, and the objective with the lower success rate is still amplified by up to this bound.

\emph{GDPO.} The normalized reward of a rollout on objective $i$ depends on its own outcome and on the number $N$ of
successes among the other $G-1$ rollouts: it equals $\sqrt{(G-1-N)/(N+1)}$ for a success and $-\sqrt{N/(G-N)}$
for a failure. The other rollouts are independent of the rollout itself, so the expected update
$\mathbb{E}[\Delta_G]$ is exactly $\sum_i\lambda_i\,w_G(p_i)\,\nabla_\theta p_i$, where the factor $w_G$ is the
gap between the two expected values,
\begin{equation}
  w_G(p)=\mathbb{E}\bigg[\sqrt{\frac{G-1-N}{N+1}}\,\bigg]+\mathbb{E}\bigg[\sqrt{\frac{N}{G-N}}\,\bigg],
  \qquad N\sim\mathrm{Binomial}(G-1,\,p).
  \label{eq:gdpo-weight}
\end{equation}
This factor is symmetric about $p=\tfrac12$ and equals $\sqrt{G-1}$ at $p=0$ and $p=1$. GDPO also normalizes the summed advantages over the batch.
Their batch mean is already zero, so this step divides all advantages by one positive number, and we analyze the
update before it.

\emph{GRPO.} The expected update of GRPO has no such form at a finite $G$. The standard deviation $\hat s$ of a group is computed
from the weighted reward, so it is shared by all objectives and depends on their joint outcomes. The advantages
of a group do not change when all of its rewards are multiplied by a positive constant. A group whose responses
differ only in a reward with a small weight therefore contributes an update of the same size as a group whose
responses differ in a reward with a large weight. The factor $h'(p)=1$ is recovered as $G\to\infty$, where every
group of a prompt is divided by the same $\sigma$. The consequence on GSM8K is shown in
\aref{app:gsm8k-curves}.

\subsection{The Joint and Preference Decomposition}
\label{app:shaping}

The preference component and the restoring force both follow from one
decomposition of the gradient of an implicit utility. We state it for $m$ objectives.

\paragraph{Decomposition.}
Fix a prompt with $m$ binary objectives and an implicit utility $U(p)=\sum_i\lambda_ih(p_i)$ of the success
rates, with $h$ differentiable on $(0,1)$. Write $g_i=\lambda_ih'(p_i)$, $\bar g=\frac1m\sum_ig_i$ and
$\mathbf 1=(1,\dots,1)$. The gradient of $U$ is the sum of two components,
\[
  \nabla U(p)=\underbrace{\bar g\,\mathbf 1}_{\text{joint}}+\underbrace{\big(g-\bar g\,\mathbf 1\big)}_{\text{preference}},
\]
where the preference component $b(p)=g-\bar g\,\mathbf 1$ lies in the subspace $V=\{v:\sum_iv_i=0\}$. The two
components are orthogonal because $\mathbf 1^\top b(p)=\sum_ig_i-m\bar g=0$. With two objectives, $\bar g=g_+/2$
and $b(p)=\frac{g_-}{2}\,(1,-1)$, where $g_+=g_1+g_2$ and $g_-=g_1-g_2$.

\paragraph{Responses.}
The update \eqref{eq:direction} is an average over responses,
\begin{equation}
  \sum_{i=1}^m g_i\,\nabla_\theta p_i=\mathbb{E}_{y\sim\pi_\theta}\big[A(y)\,\nabla_\theta\log\pi_\theta(y)\big],
  \qquad
  A(y)=\sum_{i=1}^m g_i\,\big(R_i(y)-p_i\big),
  \label{eq:implicit}
\end{equation}
Indeed, $p_i=\mathbb{E}_{y\sim\pi_\theta}[R_i(y)]$ gives
$\nabla_\theta p_i=\mathbb{E}_{y\sim\pi_\theta}[R_i(y)\,\nabla_\theta\log\pi_\theta(y)]$, and $p_i$ can be
subtracted from $R_i(y)$ because $\mathbb{E}_{y\sim\pi_\theta}[\nabla_\theta\log\pi_\theta(y)]=0$. With two
objectives, $g_1=(g_++g_-)/2$ and $g_2=(g_+-g_-)/2$, so the advantage of a response is
\begin{equation}
  A(y)=a_0+\frac{g_{+}}{2}\,\big(R_1(y)+R_2(y)\big)+\frac{g_{-}}{2}\,\big(R_1(y)-R_2(y)\big),
  \label{eq:split}
\end{equation}
where $a_0=-\sum_ig_i\,p_i$ is the same for every response. A response that satisfies both objectives therefore
exceeds one that satisfies neither by $g_+$, and the two kinds of response that satisfy one objective differ by
$g_-$.

\paragraph{Preference.}
A direction $v\in V$ moves success between the objectives and keeps the sum of the success rates. Along every
such direction the derivative of $U$ is $\nabla U^\top v=\bar g\,\mathbf 1^\top v+b^\top v=b(p)^\top v$, so the
joint component does not contribute. The preference component vanishes if and only if $g_1=\dots=g_m$, and we
call such a $p$ balanced.

\begin{proposition}[Restoring force]
\label{thm:decomposition}
Let $h$ be strictly concave, let $p^\star$ be balanced, and let $v\in V$ with $v\neq0$. Along
$p_t=p^\star+t\,v$, for $t>0$ with $p_t\in(0,1)^m$, the pull $-b(p_t)^\top v$ of the preference component back
toward $p^\star$ is positive and strictly increasing in $t$. In particular no other point $p^\star+v$ with
$v\in V$ is balanced.
\end{proposition}

\begin{proof}
Since $\mathbf 1^\top v=0$, the pull is $-b(p_t)^\top v=-\sum_i\lambda_i\,h'(p^\star_i+t\,v_i)\,v_i$. It is
zero at $t=0$ because $p^\star$ is balanced. Since $h'$ is strictly decreasing, every term with $v_i\neq0$ is
strictly increasing in $t$, so the pull is strictly increasing and positive for $t>0$, and $b(p_t)\neq0$.
\end{proof}

\Cref{cor:balance} evaluates the preference component for the three utilities of \cref{app:implicit}.

\begin{proposition}[Preference components of the three methods]
\label{cor:balance}
Take two objectives with weights $\lambda_1,\lambda_2>0$ and success rates $p\in(0,1)^2$. The preference
component $g_-=\lambda_1h'(p_1)-\lambda_2h'(p_2)$ favors objective $1$ where it is positive and
objective $2$ where it is negative. A balance, where $g_-=0$, is stable if, as the policy moves along $(1,-1)$ toward objective $1$, $g_-$ is
positive just before the balance and negative just after it, so that the update points back toward the balance
from either side. This is the definition of \cref{app:power-utilities} for two objectives. A balance is
unstable if these signs are reversed.
\begin{enumerate}[nosep,leftmargin=2.2em,label=(\roman*)]
  \item \emph{Weighted sum (RLOO and GRPO).} Here $g_-=\lambda_1-\lambda_2$ at every policy. With equal
  weights the preference component vanishes everywhere. Otherwise it favors the objective with the larger weight
  at every policy.
  \item \emph{GDPO}, with $h(p)=2\arcsin\sqrt p$. With equal weights $g_-$ favors the objective with the higher
  success rate in the upper right triangle $p_1+p_2>1$ and the one with the lower success rate in the lower left
  triangle $p_1+p_2<1$. For any weights, $g_-$ has the sign of $\lambda_1-\lambda_2$ on the diagonal $p_1=p_2$,
  and a balance is stable in the lower left triangle and unstable in the upper right triangle, where a policy
  that moves toward one objective is pushed further toward it.
  \item \emph{PowerRL}, with $r<1$ and $\kappa=1/(1-r)$. The preference component vanishes exactly on the balance
  line $p_1/p_2=(\lambda_1/\lambda_2)^{\kappa}$, a ray from the origin that moves continuously with the weights.
  It points toward the balance line from either side, and the pull grows as either success rate moves away from
  the line. With $m$ objectives the preference component of PowerRL vanishes exactly on the ray
  $p_i\propto\lambda_i^{\kappa}$.
\end{enumerate}
\end{proposition}

\begin{proof}
Write $g_i=\lambda_ih'(p_i)$, so that $g_-=g_1-g_2$. As the policy moves along $(1,-1)$ toward objective $1$,
$g_-$ changes at the rate $\lambda_1h''(p_1)+\lambda_2h''(p_2)$. Since $g_-=0$ at a balance, the balance is stable when this
rate is negative and unstable when it is positive.

\emph{(i)} Here $h'=1$ and $g_1-g_2=\lambda_1-\lambda_2$.

\emph{(ii), equal weights.} Here $h'(p)=(p(1-p))^{-1/2}$ and $p(1-p)=\tfrac14-(p-\tfrac12)^2$, so $h'(p)$ grows
with $|p-\tfrac12|$, and $g_1>g_2$ if and only if $|p_1-\tfrac12|>|p_2-\tfrac12|$. Since
$(p_1-\tfrac12)^2-(p_2-\tfrac12)^2=(p_1-p_2)(p_1+p_2-1)$, this favors the higher success rate exactly when
$p_1+p_2>1$.

\emph{(ii), any weights.} On the diagonal, $g_1-g_2=(\lambda_1-\lambda_2)\,h'(p_1)$. At a balance
$\lambda_1h'(p_1)=\lambda_2h'(p_2)$, and factoring this common value out of the rate gives
$\lambda_1h'(p_1)\,[\phi(p_1)+\phi(p_2)]$ with $\phi=h''/h'$, that is, $\phi(p)=\frac{1}{2(1-p)}-\frac{1}{2p}$.
The function $\phi$ is increasing and $\phi(1-p)=-\phi(p)$. If $p_1+p_2>1$ then $p_2>1-p_1$, so
$\phi(p_2)>-\phi(p_1)$, the rate is positive and the balance is unstable. If $p_1+p_2<1$ the inequalities are
reversed and the balance is stable.

\emph{(iii)} The equation $\lambda_1p_1^{\,r-1}=\lambda_2p_2^{\,r-1}$ holds if and only if
$p_1/p_2=(\lambda_1/\lambda_2)^{\kappa}$, which is continuous in $\lambda$. Since $p^{\,r-1}$ is strictly
decreasing, $g_1>g_2$ if and only if $(p_1/p_2)^{1-r}<\lambda_1/\lambda_2$, so $g_-$ points toward the line from
either side. Moreover $g_1-g_2$ is strictly decreasing in $p_1$ and strictly increasing in $p_2$, so the pull
grows as either success rate moves away from the line. With $m$ objectives, $\lambda_ip_i^{\,r-1}$ is the same
for all $i$ exactly when $p_i\propto\lambda_i^{\kappa}$.
\end{proof}

\begin{figure}[t]
  \centering
  \includegraphics[width=\textwidth]{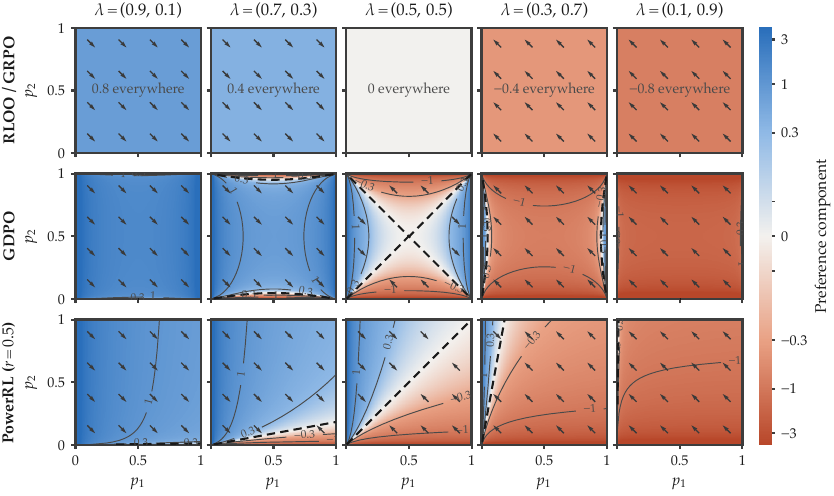}
  \caption{Preference component of the gradient of each method for two binary objectives. Arrows show its direction, and the dashed
  line is where it equals zero.}
  \label{fig:levels-preference}
\end{figure}

\paragraph{The preference component at various weights.}
\Cref{fig:levels-preference} shows the preference components of \cref{cor:balance} at five weights, and its
middle column has the equal weights of \cref{fig:components}.
Under RLOO and GRPO the preference component is the same at every policy.
Under GDPO with unequal weights it vanishes on two curves close to the edges, and between the curves it points toward the objective
with the larger weight. With equal weights it vanishes on the two diagonals (\cref{cor:balance}(ii)).
Under PowerRL with $r=0.5$ it vanishes on the ray $p_1/p_2=(\lambda_1/\lambda_2)^{2}$ and points toward this ray
from either side.

The constant preference of the weighted sum extends to every reward computed per response.

\begin{proposition}[Rewards computed per response]
\label{prop:linear}
Fix a prompt with two binary objectives and a reward $R(y)=f(R_1(y),R_2(y))$ computed per response, with
advantage $A(y)=R(y)-\mathbb{E}_{y'\sim\pi_\theta}[R(y')]$. Define the preference component of this
reward as $g_-=A(y)-A(y')$, where $y$ satisfies only objective $1$ and $y'$ satisfies only
objective $2$. Then $g_-=f(1,0)-f(0,1)$, the same at every policy. With $m$
objectives, the advantages of any two outcome patterns $o$ and $o'$ differ by $f(o)-f(o')$ at every policy.
\end{proposition}

\begin{proof}
The baseline $\mathbb{E}_{y'\sim\pi_\theta}[R(y')]$ is the same for every response, so it cancels in the
difference of two advantages, which is $f(o)-f(o')$ for outcomes $o$ and $o'$. For $o=(1,0)$ and $o'=(0,1)$ it is
$f(1,0)-f(0,1)$, which is $g_-$ by its definition.
RLOO and GRPO multiply this advantage by a positive factor shared by the group, which leaves the sign of the
difference unchanged.
\end{proof}

The definition of $g_-$ in \cref{prop:linear} agrees with $g_1-g_2$ whenever the advantage has the
form \eqref{eq:implicit}, by \eqref{eq:split}. For the weighted sum $f=\lambda_1R_1+\lambda_2R_2$ the difference
is $\lambda_1-\lambda_2$, as in \cref{cor:balance}(i).

\subsection{Characterization of Power Utilities}
\label{app:power-utilities}

This section states \cref{thm:power-utilities} formally and proves it. Fix a prompt with $m\ge2$ objectives, and let $h:(0,1)\to\mathbb{R}$ be continuously differentiable with $h'>0$. For positive weights $\lambda$, write $U_\lambda(p)=\sum_i\lambda_ih(p_i)$.

\emph{Balance and stability.} The preference component of $U_\lambda$ is zero at $p$ when all coefficients $\lambda_ih'(p_i)$ are equal. Let
\[
  Z_\lambda=\big\{p\in(0,1)^m:\ \lambda_ih'(p_i)=\lambda_jh'(p_j)\ \text{for all } i,j\big\}
\]
be the set of these points, the balance of $U_\lambda$. Moving a success rate $s$ from objective $j$ to objective $i$ takes $p$ to $p+s\,(e_i-e_j)$, where the update favors objective $i$ over objective $j$ when $\phi_{ij}(s)=\lambda_ih'(p_i+s)-\lambda_jh'(p_j-s)$ is positive. A point $p\in Z_\lambda$ is \emph{stable} if, for every pair $i\neq j$, $\phi_{ij}(s)>0$ for all sufficiently small $s<0$ and $\phi_{ij}(s)<0$ for all sufficiently small $s>0$, so that the update points back toward $p$ from either side. The set $Z_\lambda$ is \emph{closed under scaling} if $cp\in Z_\lambda$ whenever $p\in Z_\lambda$ and $cp\in(0,1)^m$ for some $c>0$.

\emph{Attainable sets.} An \emph{attainable set} is a nonempty compact subset $\mathcal{P}$ of $(0,1)^m$, which stands for the success rates the model can attain. A factor $c>1$ is \emph{admissible} for $\mathcal{P}$ if $c\mathcal{P}=\{cp:p\in\mathcal{P}\}$ still lies in $(0,1)^m$.

\begin{theoremformal}
Let $h$ and $U_\lambda$ be as above. The following statements are equivalent.
\begin{enumerate}[label=(\roman*),leftmargin=2.4em]
  \item For every positive $\lambda$, every point of $Z_\lambda$ is stable and $Z_\lambda$ is closed under scaling.
  \item The function $h$ is strictly concave and, for every positive $\lambda$, every attainable set $\mathcal{P}$ and every admissible factor $c$, the set of maximizers of $U_\lambda$ over $c\mathcal{P}$ is $c$ times the set of maximizers of $U_\lambda$ over $\mathcal{P}$.
  \item There are $r<1$, $a>0$ and $b\in\mathbb{R}$ such that $h=a\,u_r+b$.
\end{enumerate}
\end{theoremformal}

\Cref{thm:power-utilities} of the main text is the equivalence of (i) and (iii). Statement (i) contains its two requirements, that the balances are stable and that scaling all success rates by the same factor preserves the balance, and statement (iii) is the power family with $r<1$, unique up to a positive factor and an additive constant. Statement (ii) expresses the second requirement through maximizers instead of balances. When everything the model can attain improves by a common factor, the preferred outcome improves by the same factor, so the weights need not be retuned. Under (i), the proof below shows that $h$ is strictly concave. Then $h'$ is strictly decreasing and each coordinate of a point of $Z_\lambda$ determines the others, so a nonempty $Z_\lambda$ that is closed under scaling is exactly the part of one straight line through the origin that lies in $(0,1)^m$.

\begin{proof}[Proof of \cref{thm:power-utilities}]
\emph{Stability and strict concavity.}
If $h$ is strictly concave, then $h'$ is strictly decreasing, so each $\phi_{ij}$ is strictly decreasing with $\phi_{ij}(0)=0$ at every point of $Z_\lambda$, and every balance is stable. Conversely, suppose that every balance is stable for every positive $\lambda$, and let $L=\log h'$, which is continuous. For $a,b\in(0,1)$, the point $p=(a,b,b,\dots,b)$ lies in $Z_\lambda$ for the weights $\lambda_1=1/h'(a)$ and $\lambda_i=1/h'(b)$, $i\ge2$. Its stability for the pair $(1,2)$ gives $h'(a+u)/h'(a)<h'(b-u)/h'(b)$, that is,
\begin{equation}
  L(a+u)-L(a)<L(b-u)-L(b)
  \qquad\text{for all sufficiently small } u>0.
  \label{eq:stable-log}
\end{equation}
Suppose that $L$ is not strictly decreasing, so that $L(x)\le L(y)$ for some $x<y$. Then $L$ attains its maximum over $[x,y]$ at some $c\in(x,y]$, and $L(c-u)\le L(c)$ for $0<u\le c-x$. With $b=c$, \eqref{eq:stable-log} shows that every $a\in(0,1)$ has $L(a+u)<L(a)$ for all sufficiently small $u>0$. Now let $t$ be a point at which $L$ attains its minimum over $[x,y]$. If $t<y$, then $L(t+u)<L(t)$ for small $u>0$, which contradicts the choice of $t$. The minimum is thus attained only at $y$, so $L(x)>L(y)$, a contradiction. Hence $L$ is strictly decreasing, and so is $h'$, which means that $h$ is strictly concave.

Each of the three statements thus makes $h$ strictly concave: (i) by the argument above, (ii) by assumption, and (iii) since $r<1$. Conversely, every balance is stable once $h$ is strictly concave. It therefore remains to prove, for a strictly concave $h$, that the scaling properties in (i) and (ii) and the form (iii) are equivalent. The two scaling properties are linked to the power family through the identity
\begin{equation}
  \frac{h'(ca)}{h'(cb)}=\frac{h'(a)}{h'(b)}
  \qquad\text{for all } a,b\in(0,1) \text{ and } c>0 \text{ with } ca,cb\in(0,1).
  \label{eq:scale-identity}
\end{equation}

\emph{Step 1: (i) implies \eqref{eq:scale-identity}.}
Fix $a$, $b$ and $c$ as in \eqref{eq:scale-identity}, and let $p=(a,b,b,\dots,b)$. Choose positive weights with $\lambda_1h'(a)=\lambda_ih'(b)$ for every $i\ge2$, so that $p\in Z_\lambda$. By (i), $cp\in Z_\lambda$, which gives $\lambda_1h'(ca)=\lambda_2h'(cb)$. Dividing by $\lambda_1h'(a)=\lambda_2h'(b)$ yields \eqref{eq:scale-identity}.

\emph{Step 2: (ii) implies \eqref{eq:scale-identity}.}
It suffices to consider $c>1$, since the case $c<1$ follows by exchanging the roles of $(a,b)$ and $(ca,cb)$. Fix $c>1$ and $a,b\in(0,1/c)$. Let $\mathcal{P}$ be a short closed segment of points $(a+t,b-t)$ centered at $t=0$, with any other coordinates held fixed in $(0,1/c)$. Choose positive weights such that $\lambda_1h'(a)=\lambda_2h'(b)$. Strict concavity then makes $t=0$ the unique maximizer of $U_\lambda$ on the segment. By (ii), its scaled midpoint maximizes the same utility on the expanded segment, and the first-order condition there gives $\lambda_1h'(ca)=\lambda_2h'(cb)$, which is \eqref{eq:scale-identity}.

\emph{Step 3: \eqref{eq:scale-identity} implies (iii).}
For any $0<x<y<1$, take $a=x$, $b=\sqrt{xy}$ and $c=\sqrt{y/x}$. The identity yields $h'(\sqrt{xy})^2=h'(x)\,h'(y)$. Thus the continuous function $\ell(s)=\log h'(e^s)$ on $(-\infty,0)$ satisfies $\ell((s+t)/2)=(\ell(s)+\ell(t))/2$. Iterating this identity gives linear interpolation at every dyadic fraction of each interval, and continuity extends it to the entire interval. Hence $\ell$ is affine and $h'(p)=Kp^{\,r-1}$ for some $K>0$. Strict concavity gives $r<1$, and integrating yields $h=K\,u_r+B$ for a constant $B$, including the logarithm at $r=0$.

\emph{Step 4: (iii) implies (i) and (ii).}
Let $h=a\,u_r+b$ with $r<1$ and $a>0$. The coefficients $\lambda_ih'(p_i)=a\,\lambda_ip_i^{\,r-1}$ are all equal exactly when each $p_i$ is proportional to $\lambda_i^{1/(1-r)}$, so $Z_\lambda$ is the part of a ray from the origin that lies in $(0,1)^m$. This is (i). For (ii), direct substitution gives, for any $p,q\in\mathcal{P}$,
\[
  U_\lambda(cp)-U_\lambda(cq)=c^{\,r}\,\big(U_\lambda(p)-U_\lambda(q)\big),
\]
which also holds at $r=0$ since $\log(cp_i)=\log c+\log p_i$. The factor $c^{\,r}$ is positive, so scaling preserves all utility rankings, including ties. The set of maximizers over $c\mathcal{P}$ is therefore precisely the scaled set of maximizers over $\mathcal{P}$.
\end{proof}

With two objectives, statement (i) says that the line of \cref{fig:components} and the dashed line of \cref{fig:levels-preference}, where the preference component is zero, is a straight line through the origin at every weight. The two curves on which the preference component of GDPO is zero are not of this form, in agreement with the theorem.

\subsection{The Gradient and Training Dynamics}
\label{app:response}

The utility gradient specifies how strongly each objective is favored in an update, while the policy's parameter response determines how this update translates into changes in success rates. Together, they determine how the policy moves and where it settles.

For a fixed prompt, the expected update direction is $\nabla_\theta U=\sum_i g_i\nabla_\theta p_i$, where $g_i=\lambda_i h'(p_i)$. A gradient step $\Delta\theta=\eta\nabla_\theta U$ changes the success rates by
\begin{equation}
  \Delta p_k\approx\eta\sum_{i=1}^m M_{ki}g_i,
  \qquad
  M_{ki}=\langle\nabla_\theta p_k,\nabla_\theta p_i\rangle.
  \label{eq:response}
\end{equation}
The coefficients $g$ describe the utility's incentives, and the response matrix $M$ describes how the policy responds to the update~\citep{schaul2019ray}. For two objectives, substituting $g_1=(g_++g_-)/2$ and $g_2=(g_+-g_-)/2$ gives
\begin{equation}
  \Delta(p_1-p_2)\approx\frac{\eta}{2}
  \left[(M_{11}-M_{22})g_++(M_{11}+M_{22}-2M_{12})g_-\right].
  \label{eq:balance-dynamics}
\end{equation}
The first term is the drift created by unequal responses to the joint component. The second is the preference component.

Early in training the first term can dominate, and the policy moves toward the objective that responds more strongly. For PowerRL the second term grows as the policy moves away from its balance, until it offsets the first term and the policy turns back. The policy settles where the update vanishes, $Mg\approx0$, a point that depends on both the gradient and the parameters.

\subsection{The Estimator for Binary Rewards}
\label{app:est-binary}
\label{app:est-trunc}

This section proves the claim of \cref{sec:estimator} that the advantage of \cref{alg:powerrl} is unbiased for
the first $G$ terms of an expansion of the PowerRL gradient \eqref{eq:gradient}. We first define these terms,
the order-$G$ truncation of the gradient, then state and prove the result (\cref{prop:loo}), and finally discuss
the baseline, two special cases and the form of the truncated objective.

\paragraph{Notation.}
The advantage of the PowerRL estimator is a $\lambda$-weighted sum over objectives, $A_j=\sum_i\lambda_iA_{ij}$, and so is the
objective. In this section and in \cref{app:est-cont} it therefore suffices to treat one objective at one prompt, and we drop the indices $i$ and $x$.
Write $q=1-p$ and $c_k=\prod_{\ell=1}^{k}(1-r/\ell)$, with $c_0=1$.

\paragraph{The order-$G$ truncation.}
The binomial series $p^{r-1}=(1-q)^{r-1}=\sum_{k\ge0}c_kq^k$ converges for $0<p\le1$, so the gradient
\eqref{eq:gradient} is $\nabla_\theta J_r=p^{r-1}\nabla_\theta p=\sum_{k\ge0}c_kq^k\,\nabla_\theta p$.
The term $q^k$ is the probability that $k$ responses all fail, which the other $G-1$ responses of a group
estimate without bias for $k\le G-1$. The order-$G$ truncation therefore keeps the first $G$ terms:
\begin{equation}
  \nabla_\theta J_r^{(G)}=\sum_{k=0}^{G-1}c_kq^k\,\nabla_\theta p,
  \qquad
  J_r^{(G)}=\sum_{k=1}^{G}\frac{c_{k-1}}{k}\,\big(\mathrm{pass@}k-1\big),
  \label{eq:trunc}
\end{equation}
where the second form follows from $\nabla_\theta\,\mathrm{pass@}k=\nabla_\theta(1-q^k)=kq^{k-1}\nabla_\theta p$.
The remaining terms vanish as the group grows: $\nabla_\theta J_r^{(G)}\to\nabla_\theta J_r$ as $G\to\infty$ for
every $p>0$.

\begin{proposition}[Unbiasedness for binary rewards]
\label{prop:loo}
Let $R_j\in\{0,1\}$, $n=\sum_jR_j$ and $n_{-j}=n-R_j$. The advantage of \cref{alg:powerrl} with its
leave-one-out baseline,
\begin{equation}
  A_j=\frac{G\,R_j}{n}\prod_{\ell=n+1}^{G}\Big(1-\frac r\ell\Big)
  -\frac{n_{-j}}{G-1}\cdot\frac{G}{n_{-j}+1}\prod_{\ell=n_{-j}+2}^{G}\Big(1-\frac r\ell\Big)
  \label{eq:loo}
\end{equation}
(the first term is zero when $n=0$), satisfies $\mathbb{E}\big[\frac1G\sum_jA_j\psi_j\big]=\nabla_\theta J_r^{(G)}$.
This is the single-objective binary case of \eqref{eq:advantage-cont}, and the same holds for the
first term alone.
\end{proposition}

\begin{proof}
The proof constructs an unbiased weight for a success (Step 1), brings it into closed form (Step 2), and shows
that the baseline does not change the expectation (Step 3).

\emph{Step 1: an unbiased weight.}
Fix $j$ and let $F_{-j}=G-1-n_{-j}$ count the failures among the other $G-1$ rollouts; then
$F_{-j}\sim\mathrm{Bin}(G-1,q)$, independent of $Y_j$.
For $k\le G-1$, $\binom{F_{-j}}{k}\big/\binom{G-1}{k}$ is the fraction of $k$-subsets of the other rollouts
in which every rollout fails, so its mean is $q^k$.
Hence $W_j=\sum_{k=0}^{G-1}c_k\binom{F_{-j}}{k}\big/\binom{G-1}{k}$ has mean $\sum_{k<G}c_kq^k$, and by
independence
$\mathbb{E}[R_jW_j\psi_j]=\mathbb{E}[W_j]\,\mathbb{E}[R_j\psi_j]=\sum_{k<G}c_kq^k\,\nabla_\theta p
=\nabla_\theta J_r^{(G)}$.
So $\frac1G\sum_jR_jW_j\psi_j$ is unbiased.

\emph{Step 2: closed form.}
Write $F=F_{-j}$. The sum that defines $W_j$ stops at $k=F$, and the Chu--Vandermonde identity evaluates it:
\[
  W_j=\sum_{k=0}^{F}c_k\binom{F}{k}\Big/\binom{G-1}{k}=\prod_{t=0}^{F-1}\frac{G-r-t}{G-1-t}.
\]
(In the notation $x^{\overline{k}}=x(x+1)\cdots(x+k-1)$, we have $c_k=(1-r)^{\overline{k}}/k!$ and
$\binom Fk\big/\binom{G-1}{k}=(-F)^{\overline{k}}/(1-G)^{\overline{k}}$, so the sum is
${}_2F_1(-F,1-r;1-G;1)$, and the identity ${}_2F_1(-F,\beta;\gamma;1)=(\gamma-\beta)^{\overline{F}}/\gamma^{\overline{F}}$
applies.)
When $R_j=1$ the group has $n=G-F$ successes, and the product equals
$\prod_{\ell=n+1}^{G}(\ell-r)\big/\prod_{\ell=n}^{G-1}\ell=\frac Gn\prod_{\ell=n+1}^{G}(1-r/\ell)$,
so $R_jW_j=\frac{G\,R_j}{n}\prod_{\ell=n+1}^{G}(1-r/\ell)$, the first term of \eqref{eq:loo}.

\emph{Step 3: baseline.}
The second term of \eqref{eq:loo} depends only on the rollouts other than $j$, so its product with
$\psi_j$ has mean zero.
\end{proof}

\paragraph{The baseline.}
The second term of \eqref{eq:loo} is the leave-one-out baseline of \cref{alg:powerrl}. It depends only on the
rollouts other than $j$, so it does not bias the update (Step 3), and it is subtracted to reduce the variance of
the update.
With $m$ objectives, the baseline of \cref{alg:powerrl} is
$\bar a_j=\sum_i\lambda_i\,\frac{n_{i,-j}}{G-1}\,w_r(n_{i,-j}+1)$, where $n_{i,-j}=n_i-R_{ij}$ counts the
successes of objective $i$ among the other responses and $w_r$ is the weight of \cref{sec:estimator}.

\paragraph{Special cases.}
At $r=0$ the weight of a success is $G/n$ and the successes share the gradient equally; at
$r=1$ it is $1$ and $A_j=R_j-\frac{n_{-j}}{G-1}$, which is RLOO.
If $n=0$, every $A_j$ is zero.

\paragraph{The truncated objective as a sum of pass@$k$.}
The second form of \eqref{eq:trunc} shows what the truncated objective optimizes, and \cref{app:maze-r} uses it
to interpret the exponent $r$.
For $0<r\le1$, $rc_{k-1}/k$ is the probability that a Sibuya($r$) budget~\citep{sibuya1979} equals $k$, so $J_r^{(G)}$ is a
weighted sum of pass@$k$ over the budgets $k\le G$.
At $r=1$ the truncation is exact ($c_k=0$ for $k\ge1$).

\subsection{The Estimator for Continuous Rewards}
\label{app:est-cont}

This section extends \cref{prop:loo} to continuous rewards.
For $R_j\in[0,1]$, \eqref{eq:cont} applies \eqref{eq:objective} to the events $\{R\ge\tau\}$, whose success
probability is $S(\tau)$; its order-$G$ truncation is
$\nabla_\theta J^{\mathrm{cont},(G)}_r=\int_0^1\sum_{k<G}c_k(1-S(\tau))^k\,\nabla_\theta S(\tau)\,d\tau$.

\begin{proposition}[Unbiasedness for continuous rewards]
\label{prop:cont}
Sort the group's rewards, $R_{(1)}\ge\dots\ge R_{(G)}$, set $R_{(G+1)}=0$, and let $\operatorname{rank}(j)$ be the rank of
rollout $j$ (ties broken arbitrarily).
Sort the other $G-1$ rewards in the same way, $R^{-j}_{(1)}\ge\dots\ge R^{-j}_{(G-1)}$, and set
$R^{-j}_{(G)}=0$.
Then
\begin{equation}
  A_j=\sum_{k=\operatorname{rank}(j)}^{G}\frac{G\,\big(R_{(k)}-R_{(k+1)}\big)}{k}\prod_{\ell=k+1}^{G}\Big(1-\frac r\ell\Big)
  -\sum_{k=1}^{G-1}\frac{k}{G-1}\cdot\frac{G\,\big(R^{-j}_{(k)}-R^{-j}_{(k+1)}\big)}{k+1}\prod_{\ell=k+2}^{G}\Big(1-\frac r\ell\Big)
  \label{eq:loo-cont}
\end{equation}
equals $\int_0^1A_j(\tau)\,d\tau$, where $A_j(\tau)$ is \eqref{eq:loo} for the binary rewards
$\mathbf{1}\{R_j\ge\tau\}$, and $\mathbb{E}\big[\frac1G\sum_jA_j\psi_j\big]=\nabla_\theta J^{\mathrm{cont},(G)}_r$.
This is the advantage \eqref{eq:advantage-cont} of the main text for one objective, and the same holds for
the first sum alone.
\end{proposition}

\begin{proof}
For $\tau\in(R_{(k+1)},R_{(k)}]$ exactly $k$ rollouts have $R\ge\tau$, and rollout $j$ is one of them if
and only if $\operatorname{rank}(j)\le k$; an interval with tied endpoints is empty, so ties do not matter.
For $\tau>R_{(1)}$ no rollout succeeds and $A_j(\tau)=0$.
Integrating the first term of \eqref{eq:loo} over these intervals gives the first sum of
\eqref{eq:loo-cont}.
In the same way, exactly $k$ of the other rollouts succeed for $\tau\in(R^{-j}_{(k+1)},R^{-j}_{(k)}]$, which
gives the second sum.
For each $\tau$, \cref{prop:loo} applied to the events $\{R\ge\tau\}$ gives
$\mathbb{E}\big[\frac1G\sum_jA_j(\tau)\psi_j\big]=\sum_{k<G}c_k(1-S(\tau))^k\,\nabla_\theta S(\tau)$.
Since $A_j(\tau)$ is bounded and $\mathbb{E}\|\psi_j\|<\infty$, Fubini's theorem exchanges the expectation
and the integral over $\tau$.
\end{proof}

For binary rewards only the gap at $k=n$ is nonzero, so \eqref{eq:loo-cont} reduces to \eqref{eq:loo}, and
binary and continuous objectives can be mixed in one advantage.
At $r=1$ every gap has the weight $1$ and both sums collapse to
$A_j=R_j-\frac1{G-1}\sum_{j'\ne j}R_{j'}$, which is RLOO on the raw reward.
\section{Maze Navigation}
\label{app:maze}

Maze navigation is a small-scale task where the attainable frontier is known and the training configuration is cheap to vary.
We use it to examine how the exponent $r$ trades convergence speed against coverage (\cref{app:maze-r}) and where each
method ends when two objectives conflict (\cref{app:conflict}).

\begin{figure}[h]
  \centering
  \includegraphics[width=0.34\textwidth]{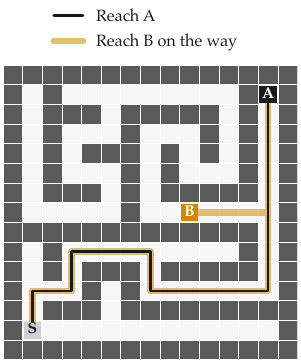}
  \caption{A maze that the policy reads as a token grid. Reaching \texttt{B} requires a detour off the path to \texttt{A}.}
  \label{fig:maze-schematic}
\end{figure}

\subsection{Task and Setup}
\label{app:maze-setup}
Each prompt is a maze rendered as a token grid with a start \texttt{S} and two goals,
\texttt{A} and \texttt{B} (\cref{fig:maze-schematic}).
The policy is a decoder-only transformer with fewer than 5M parameters that emits moves (up, down, left, right or stop)
until it reaches \texttt{A}, stops, or runs out of steps.
Goal \texttt{A} is the terminal square, and goal \texttt{B} lies off the path to it. Visiting either square earns its binary reward. To earn both in one rollout, the agent must detour to \texttt{B} before reaching \texttt{A}.
We initialize the policy by supervised fine-tuning on a set of demonstrations, chosen so that reaching
\texttt{A} is moderately hard and reaching \texttt{B} is rare. All settings are listed in \cref{tab:maze-settings,tab:budgets}.

We first study the choice of $r$ with equal weights $\lambda=(0.5,0.5)$, comparing GDPO, RLOO ($r=1$) and PowerRL at $r=0$, $0.25$, $0.5$ and $0.75$. Each prompt is a $9\times9$ maze without loops, rendered as a $19\times19$ token grid, and \texttt{B} is at least as far from the start as \texttt{A}. The step budget exceeds the shortest route through \texttt{B} by two moves. Both objectives can therefore be achieved on every maze, but only by a rollout that makes almost no wrong move.

We then examine where each method ends when the two objectives conflict, comparing PowerRL at $r=0.5$ with RLOO, GDPO and GRPO. Each prompt is a $7\times7$ maze rendered as a $15\times15$ token grid. Let $p_A$ and $p_B$ be the success rates of reaching \texttt{A} and \texttt{B}, averaged over mazes. The step budget lets us control how often the two objectives conflict, and we set it so that no rollout can achieve both objectives on a fraction $q$ of the mazes. Therefore, the frontier a policy can reach is $p_A+p_B=2-q$. We vary $q$ and the weights.

\Cref{tab:maze-settings} lists the settings shared by all maze experiments, and \cref{tab:budgets} lists the budget of each experiment.

\paragraph{Initialization, loss and evaluation.}
The initialization is a supervised fine-tune on a mixture of noisy shortest-path demonstrations (go-to-\texttt{A},
go-to-\texttt{B}-then-\texttt{A}, and stop-at-random-cell).
The loss is $-\frac1{PG}\sum_x\sum_jA_j\log\pi_\theta(y_j\mid x)$ over the $P$ prompts of a step, and all
methods in a setting share the learning rate.
Pass@$k$ on held-out mazes uses the unbiased estimator of \citet{chen2021codex}.

\begin{table}[H]
  \centering
  \footnotesize
  \begin{tabular}{l p{0.74\textwidth}}
    \toprule
    Setting & Value \\
    \midrule
    Maze & token grid with start \texttt{S} and goals \texttt{A} and \texttt{B}; $9\times9$ cells without loops, rendered as a $19\times19$ grid, in the study of $r$, and $7\times7$ cells, rendered as a $15\times15$ grid, in the conflict experiment \\
    Actions & U/D/L/R or \texttt{<STOP>}; episode ends at \texttt{A}, on \texttt{<STOP>}, or at the step budget \\
    Policy & 4.89M-parameter decoder-only transformer (4.84M on the $7\times7$ maze) \\
    Initialization & supervised fine-tuning on noisy shortest-path demonstrations (see above) \\
    Initial success & $(p_A,p_B)=(0.098,0.008)$ in the study of $r$ and $(0.105,0.003)$ in the conflict experiment \\
    Rollouts per prompt & $G=32$, and $G=8$ in one split of the study of $r$ \\
    Optimizer & Adam, $\beta=(0.9,0.99)$, gradient clipping at $1.0$, constant learning rate \\
    Sampling & on-policy, temperature 1, fresh mazes every step \\
    Regularization & none (no ratio clipping, KL, or entropy term) \\
    Seeds & 3; seed $k$ of every method sees the same maze sequence \\
    Hardware & NVIDIA L40, with three to five runs sharing one GPU \\
    Evaluation & held-out mazes; 128 samples per maze for learning curves, 1{,}024 for pass@$k$ and final endpoints \\
    Step budget & the shortest route through \texttt{B} plus two moves in the study of $r$; $d(\texttt{S},\texttt{A})+12$ in the conflict experiment, so that the detour does not fit on a fraction $q$ of mazes \\
    \bottomrule
  \end{tabular}
  \caption{Settings shared by all maze experiments.}
  \label{tab:maze-settings}
\end{table}

\begin{table}[H]
  \centering
  \footnotesize
  \begin{tabular}{lllrrrrr}
    \toprule
    Experiment & Objectives & Prompts$\times G$ & Steps & LR & Seeds & Eval mazes & Hours \\
    \midrule
    Exponent $r$ (\cref{fig:maze-r}) & \texttt{A}, \texttt{B} & $128\times32$ & 10{,}000 & $1\times10^{-4}$ & 3 & 512 & 8 \\
     & \texttt{A}, \texttt{B} & $512\times8$ & 10{,}000 & $1\times10^{-4}$ & 3 & 512 & 20 \\
    Conflict (\cref{fig:conflict}) & \texttt{A}, \texttt{B} & $256\times32$ & 2{,}000 & $3\times10^{-5}$ & 3 & 1{,}024 per $q$ & 5 \\
    \bottomrule
  \end{tabular}
  \caption{Per-experiment budgets.
  Prompts$\times G$ is the number of prompts and rollouts per prompt in each step.
  Hours is the median wall-clock time of one run.
  For the study of $r$, the values after training average the evaluations at steps 9{,}000, 9{,}500 and 10{,}000.}
  \label{tab:budgets}
\end{table}

\subsection{The Exponent $r$ Trades Convergence Speed Against Coverage}
\label{app:maze-r}

\begin{figure}[h]
  \centering
  \includegraphics[width=\textwidth]{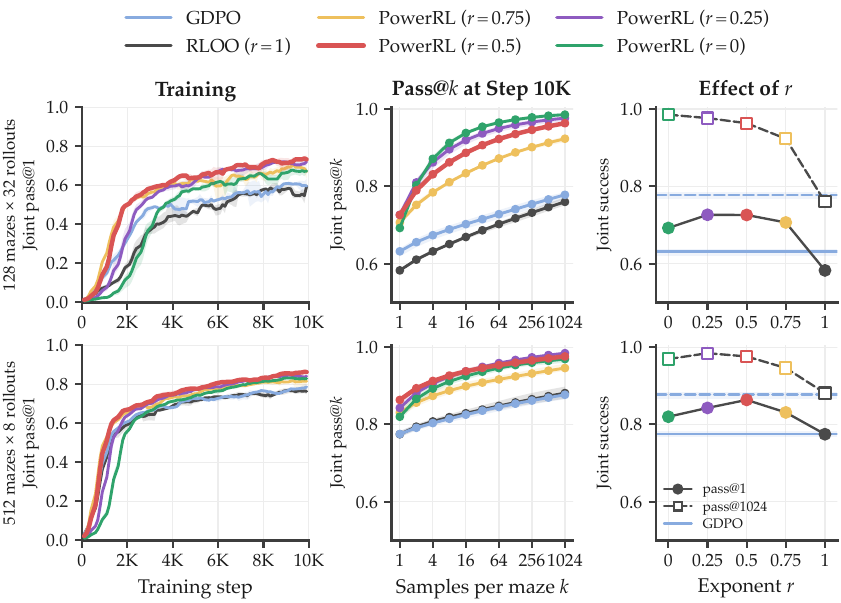}
  \caption{\textbf{PowerRL at $r=0.5$ converges fast and keeps high coverage.}
  Joint success on held-out $9\times9$ mazes. The rows split the same number of rollouts per step in two ways.
  The left column shows joint pass@1 during training, the middle column joint pass@$k$ after 10{,}000 steps, and the
  right column joint pass@1 and pass@1024 after 10{,}000 steps against $r$, with GDPO as horizontal lines.
  Lines and markers are seed means, and bands the seed range.}
  \label{fig:maze-r}
\end{figure}

Every method uses 4{,}096 rollouts per step for 10{,}000 steps, split either into 128 mazes with 32 rollouts each or
into 512 mazes with 8 rollouts each. We report joint success, the event that a single rollout reaches both \texttt{A} and \texttt{B}.

\paragraph{Pass@1 and pass@$k$.}
Pass@$k$ is the probability that at least one of $k$ rollouts on a maze succeeds, averaged over mazes.
Pass@1 is the usual success rate. Pass@$k$ at a large $k$ measures coverage, the fraction of mazes on which the
policy still places some probability on a solution. The two can move apart, because a policy that has abandoned
an objective on a maze does not recover it with more rollouts.
The exponent $r$ sets the trade-off between them. The PowerRL objective is a weighted sum of the pass@$k$ of
every objective, and a smaller $r$ moves the weight toward larger $k$, while $r=1$ keeps only pass@1
(\cref{app:est-trunc}).

\paragraph{GDPO and RLOO lose coverage.}
\Cref{fig:maze-r} shows the results when both rewards are attainable. With equal weights and 32 training rollouts per maze, the agent visits \texttt{B} and reaches \texttt{A} in \(73\%\) of test rollouts with PowerRL (\(r=0.5\)), \(58\%\) with RLOO, and \(63\%\) with GDPO. GDPO and RLOO also have the lowest coverage.
With 32 rollouts per maze, their policies never reach \texttt{A} on about one maze out of eight in 1{,}024
rollouts, and the same holds for \texttt{B}. An objective is abandoned maze by maze, consistent with the preference components in \cref{cor:balance}(i)--(ii). PowerRL with $r\le0.5$ keeps both objectives reachable on
almost every maze.

\paragraph{PowerRL at $r=0.5$ converges fast at a small cost in coverage.}
Within PowerRL the exponent trades convergence speed against coverage. PowerRL at $r=0.5$ and at $r=0.75$ take
off at the same time and earlier than every other method. Below $r=0.5$ training slows down, and at $r=0$ it
takes about $1.75$ times as many steps as at $r=0.5$ to reach a joint success of one half under both splits.
After 10{,}000 steps, PowerRL at $r=0.5$ has the highest pass@1 under one split and ties for it under the
other, and its pass@1024 is within about $0.02$ of the best value, which a smaller $r$ attains.
Above $r=0.5$ coverage falls and training is no faster. PowerRL at $r=0.5$ is therefore the smallest exponent
that does not slow training, and it exchanges only a small amount of coverage. We use it as the default in all
other experiments.

\paragraph{More mazes with fewer rollouts.}
With the same number of rollouts per step, 512 mazes with 8 rollouts each learn faster and end higher than 128
mazes with 32 rollouts each, for every method, and the order of the methods is unchanged. The PowerRL estimator
therefore remains effective with groups of 8 rollouts. All curves are still rising slowly after 10{,}000 steps,
so these results compare the methods at a fixed training budget.

\subsection{The Endpoints of PowerRL Are Highly Predictable}
\label{app:conflict}

\begin{figure}[!htbp]
  \centering
  \includegraphics[width=0.95\textwidth]{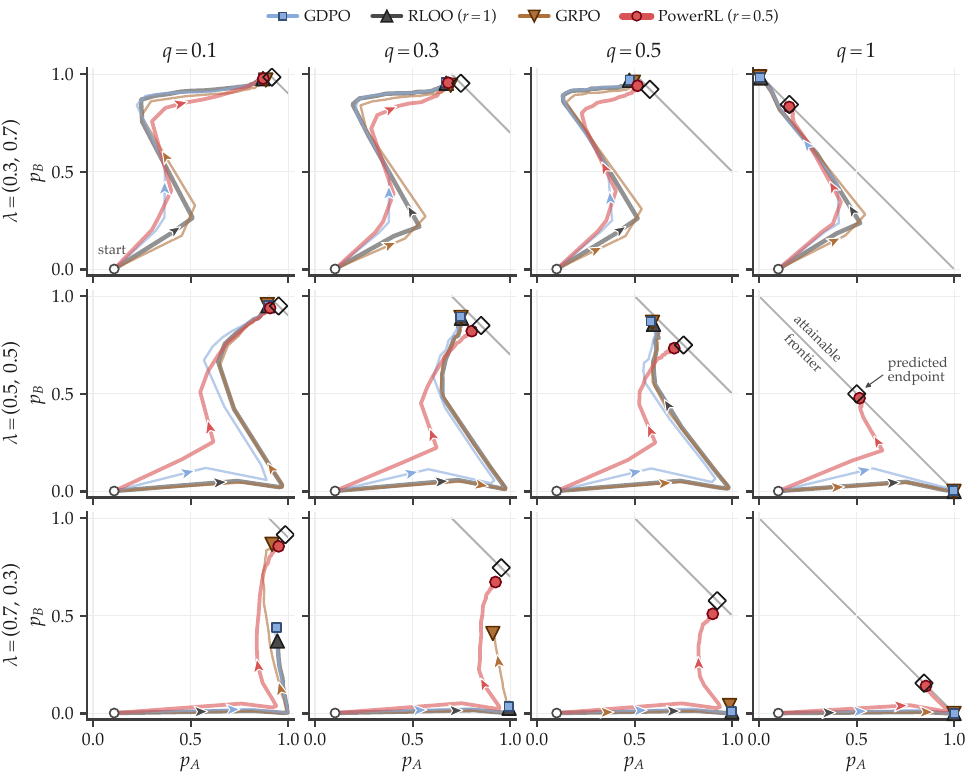}
  \caption{\textbf{PowerRL gives stable, preference-dependent endpoints on conflicting objectives.}
  Columns vary $q$, the fraction of mazes on which \texttt{A} and \texttt{B} cannot both be reached; rows vary $(\lambda_A,\lambda_B)$. The diamond is the target of PowerRL at $r=0.5$, the point of the frontier where its preference component equals zero on every conflicting maze.
  Endpoint markers are those of \cref{fig:maze-exclusive}.
  RLOO, GDPO and GRPO often do not translate the weights into controlled
  endpoints and end at a corner.}
  \label{fig:conflict}
\end{figure}

\Cref{fig:conflict} shows training trajectories for four conflict levels $q$ (columns) and three
weightings that favor \texttt{B}, treat both equally, or favor \texttt{A} (rows).
On a conflicting maze no rollout reaches both \texttt{A} and \texttt{B}, so the two success rates on it cannot
sum to more than one, and the preference component decides how they are split.
The target of PowerRL splits every conflicting maze at the balance
$p_A/p_B=(\lambda_A/\lambda_B)^{1/(1-r)}$, where its preference
component vanishes (\cref{sec:restore}), and achieves both objectives on every other maze.
The axes show success rates averaged over all mazes, so the target lies at $p_A=(1-q)+q\,s_A$ and $p_B=(1-q)+q\,s_B$, with $s_A/s_B$ at the balance and $s_A+s_B=1$, and for $q<1$ the ratio of the plotted rates is closer to one than the balance ratio.

With equal weights, PowerRL splits the conflicting mazes almost evenly between \texttt{A} and \texttt{B}, as its
balance predicts. In contrast, the preference components of RLOO, GDPO and GRPO vanish
wherever the two success rates sum to one, so nothing in their gradients sets the split, and their endpoints
are determined by the training dynamics.

\paragraph{Fully exclusive prompts ($q=1$).}
RLOO, GDPO and GRPO end at the corner of the larger weight, where their utilities are largest on the frontier (\cref{cor:balance}). With equal weights, where their utilities are
flat, every seed ends at the corner of \texttt{A}, which is the objective the initial policy already favors.
PowerRL ends close to its target allocation $p_i^\star\propto\lambda_i^{1/(1-r)}$. For all three weightings each success rate is within $0.03$ of the target.

\paragraph{Mixed prompts ($q<1$).}
RLOO and GDPO still end at a corner, and which corner is set by the habit learned on compatible mazes. Whenever the weight of \texttt{B} is not small they end on the side of \texttt{B}, and once
the weight of \texttt{A} dominates they switch to the corner of \texttt{A} and largely abandon \texttt{B} on compatible
mazes as well. GRPO follows the same pattern, except that it keeps more of \texttt{B} at $q\le0.3$ when the weight of \texttt{A} dominates.
PowerRL moves smoothly with $\lambda$ and keeps both objectives on compatible mazes.
Its endpoints are farther from the target than at $q=1$, by up to $0.07$ in a success rate. At the end of training they are still below the frontier and rising slowly.

\section{GSM8K}
\label{app:exp-gsm8k}
\label{app:params}\label{app:additional-exp}\label{app:additional}

\subsection{Setup}
\label{app:params-gsm8k}

\ifdefined\gsmDetailsInAppendix
We train Qwen3-0.6B-Base~\citep{yang2025qwen3} on GSM8K~\citep{cobbe2021gsm8k} with two binary rewards, \emph{correct} if the answer is correct and \emph{short} if the response has at most $L=120$ tokens. One policy is trained for five preference levels with $\lambda_{\mathrm{short}}\in\{0.1,0.3,0.5,0.7,0.9\}$ and $\lambda_{\mathrm{correct}}=1-\lambda_{\mathrm{short}}$. We compare PowerRL at $r=0.5$ with its two endpoints, RLOO ($r=1$) and PowerRL ($r=0$), and with GDPO and GRPO.
\fi

\Cref{tab:gsm8k-settings} lists the training settings of PowerRL at each exponent, GDPO and GRPO.

The GPU hours in the settings tables of this appendix count the training steps of one run and exclude validation.

\begin{table}[!htb]
  \centering
  \scriptsize
  \setlength{\tabcolsep}{3pt}\renewcommand{\arraystretch}{1.15}
  \fitwidth{\begin{tabular}{>{\bfseries}l l l l}
    \toprule
    \normalfont\textbf{Hyperparameter} & PowerRL & GDPO & GRPO \\
    \midrule
    Gradient estimator & PowerRL & GDPO & GRPO \\
    Exponent $r$ & $\{0,0.25,0.5,0.75,1\}$ & n/a & n/a \\
    Batch normalization & none & batch whitening & none \\
    Model & Qwen3-0.6B-Base & Qwen3-0.6B-Base & Qwen3-0.6B-Base \\
    Rewards & correct, short & correct, short & correct, short \\
    Weight $\lambda_{\mathrm{short}}$ & $\{0.1,0.3,0.5,0.7,0.9\}$ & $\{0.1,0.3,0.5,0.7,0.9\}$ & $\{0.1,0.3,0.5,0.7,0.9\}$ \\
    Weight $\lambda_{\mathrm{correct}}$ & $1-\lambda_{\mathrm{short}}$ & $1-\lambda_{\mathrm{short}}$ & $1-\lambda_{\mathrm{short}}$ \\
    Learning rate / schedule & $10^{-6}$ / constant & $10^{-6}$ / constant & $10^{-6}$ / constant \\
    Prompts $\times$ rollouts / step & $128\times16$ & $128\times16$ & $128\times16$ \\
    Policy epochs & 1 & 1 & 1 \\
    Rollout temperature & 1.0 & 1.0 & 1.0 \\
    Entropy coef.\ / KL loss & 0 / disabled & 0 / disabled & 0 / disabled \\
    Training steps & 600 & 600 & 600 \\
    Seeds & 5 per exponent & 5 & 5 \\
    Val.\ interval / rollouts / temp. & 20 steps / 16 / 1.0 & 20 steps / 16 / 1.0 & 20 steps / 16 / 1.0 \\
    Validation sets & GSM8K test, MATH-500 & GSM8K test, MATH-500 & GSM8K test, MATH-500 \\
    Hardware / run & 1 NVIDIA L40 & 1 NVIDIA L40 & 1 NVIDIA L40 \\
    GPU hours / run & 13--26 & 14--25 & 9--10 \\
    \bottomrule
  \end{tabular}}
  \caption{Training hyperparameters of the GSM8K experiment. PowerRL is trained once per exponent, and the run at $r=1$ is the RLOO baseline. GRPO standardizes the weighted sum of the two rewards within each group.}
  \label{tab:gsm8k-settings}
\end{table}

\paragraph{Notes.}
A response is \emph{short} if it has at most $L=120$ tokens (EOS excluded) and \emph{correct} if its final
answer matches the reference.
Each training prompt is followed by ``Brevity level: $\lambda_{\mathrm{short}}$'' and a one-sentence instruction; step 0 is
the base model, identical for all arms.
Seed $k$ of every method sees the same prompt order, so seeds are paired across methods.
The runs share one machine, and their GPU hours vary with its load and with the length of the sampled responses.
Validation uses 500 GSM8K test problems and the 316 MATH-500 problems~\citep{lightman2023verify} with numeric answers, at all five
levels.

\subsection{Per-Level Results}
\label{app:front-metrics}

\ifdefined\gsmDetailsInAppendix
\begin{figure}[!htbp]
  \centering
  \includegraphics[width=\textwidth]{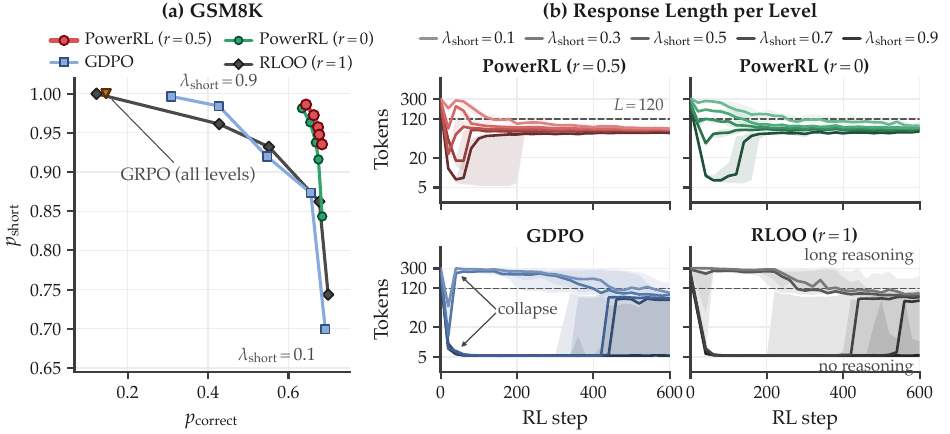}
  \caption{\textbf{GSM8K with binary correctness and length rewards.}
  (a) Success rates of the five levels on GSM8K test at the end of training. Each level of RLOO and GDPO gives up part of one objective, and the five levels of GRPO end at the same point.
  (b) Mean response length of each level against RL step. RLOO and GDPO collapse onto whichever objective the weighting favors, sacrificing the other.}
  \label{fig:gsm8k}
\end{figure}

\paragraph{RLOO and GDPO collapse into two modes.}
RLOO and GDPO move toward short responses early in training (\cref{fig:gsm8k}(b)). At the two lowest brevity weights, both methods gain accuracy but give up brevity. At the final checkpoint with equal weights, one run of each method gives short and rarely correct answers, while the other four have much higher accuracy (\cref{fig:gsm8k-reliability,tab:front-metrics,tab:front-metrics-sum}). The balance analysis in \cref{cor:balance} describes the incentive for an exchange between objectives at a given weighting.
All levels of GRPO collapse to the short corner, because standardizing the weighted reward within each group cancels the difference between the weights (\aref{app:gsm8k-curves}).

\paragraph{PowerRL learns both objectives stably and efficiently.}
The preference component of PowerRL prevents the policy from collapsing to either extreme. Every level learns reasoning that is both correct and short. Because the two objectives conflict only mildly, the five levels end close together in \cref{fig:gsm8k}(a), near the highest accuracy that any method reaches. As $\lambda_{\mathrm{short}}$ decreases, accuracy rises and brevity falls monotonically, tracing out a frontier where $\lambda$ controls the trade-off. Among the methods in \cref{fig:gsm8k}, PowerRL at $r=0.5$ reaches both objectives earliest (\cref{fig:gsm8k-curves}) and ends with the highest joint success at every level (\cref{tab:front-metrics,tab:front-metrics-sum}).
\fi

\Cref{tab:front-metrics,tab:front-metrics-sum} report, level by level, the joint rate and the two marginals at the end of training on both validation sets.

\begin{table}[H]
  \centering
  \scriptsize\setlength{\tabcolsep}{2.6pt}
  \begin{tabular}{l ccc ccc ccc}
    \toprule
    & \multicolumn{3}{c}{PowerRL ($r=0.5$)} & \multicolumn{3}{c}{PowerRL ($r=0$)} & \multicolumn{3}{c}{GDPO} \\
    \cmidrule(lr){2-4}\cmidrule(lr){5-7}\cmidrule(lr){8-10}
    $\lambda_{\mathrm{short}}$ & both & correct & short & both & correct & short & both & correct & short \\
    \midrule
    \multicolumn{10}{l}{\emph{GSM8K test (in distribution)}} \\
    0.1 & $\mathbf{0.66}{\scriptstyle\pm0.01}$ & $0.68{\scriptstyle\pm0.00}$ & $\mathbf{0.94}{\scriptstyle\pm0.01}$ & $0.61{\scriptstyle\pm0.03}$ & $0.68{\scriptstyle\pm0.01}$ & $0.84{\scriptstyle\pm0.05}$ & $0.52{\scriptstyle\pm0.13}$ & $\mathbf{0.69}{\scriptstyle\pm0.02}$ & $0.70{\scriptstyle\pm0.22}$ \\
    0.3 & $\mathbf{0.66}{\scriptstyle\pm0.01}$ & $\mathbf{0.68}{\scriptstyle\pm0.00}$ & $\mathbf{0.95}{\scriptstyle\pm0.01}$ & $0.64{\scriptstyle\pm0.01}$ & $0.67{\scriptstyle\pm0.01}$ & $0.92{\scriptstyle\pm0.01}$ & $0.60{\scriptstyle\pm0.04}$ & $0.66{\scriptstyle\pm0.01}$ & $0.87{\scriptstyle\pm0.07}$ \\
    0.5 & $\mathbf{0.66}{\scriptstyle\pm0.01}$ & $\mathbf{0.67}{\scriptstyle\pm0.00}$ & $\mathbf{0.96}{\scriptstyle\pm0.01}$ & $0.65{\scriptstyle\pm0.00}$ & $\mathbf{0.67}{\scriptstyle\pm0.01}$ & $0.94{\scriptstyle\pm0.01}$ & $0.51{\scriptstyle\pm0.22}$ & $0.55{\scriptstyle\pm0.24}$ & $0.92{\scriptstyle\pm0.09}$ \\
    0.7 & $\mathbf{0.65}{\scriptstyle\pm0.01}$ & $\mathbf{0.66}{\scriptstyle\pm0.01}$ & $0.97{\scriptstyle\pm0.01}$ & $0.64{\scriptstyle\pm0.00}$ & $0.65{\scriptstyle\pm0.01}$ & $0.96{\scriptstyle\pm0.00}$ & $0.42{\scriptstyle\pm0.27}$ & $0.43{\scriptstyle\pm0.28}$ & $\mathbf{0.98}{\scriptstyle\pm0.02}$ \\
    0.9 & $\mathbf{0.64}{\scriptstyle\pm0.00}$ & $\mathbf{0.64}{\scriptstyle\pm0.00}$ & $0.99{\scriptstyle\pm0.00}$ & $0.63{\scriptstyle\pm0.00}$ & $0.63{\scriptstyle\pm0.01}$ & $0.98{\scriptstyle\pm0.00}$ & $0.31{\scriptstyle\pm0.24}$ & $0.31{\scriptstyle\pm0.25}$ & $\mathbf{1.00}{\scriptstyle\pm0.01}$ \\
    \midrule
    \multicolumn{10}{l}{\emph{MATH-500, numeric answers (out of distribution)}} \\
    0.1 & $\mathbf{0.26}{\scriptstyle\pm0.01}$ & $0.40{\scriptstyle\pm0.02}$ & $\mathbf{0.47}{\scriptstyle\pm0.04}$ & $0.20{\scriptstyle\pm0.02}$ & $0.42{\scriptstyle\pm0.02}$ & $0.34{\scriptstyle\pm0.05}$ & $0.14{\scriptstyle\pm0.08}$ & $\mathbf{0.46}{\scriptstyle\pm0.04}$ & $0.23{\scriptstyle\pm0.15}$ \\
    0.3 & $\mathbf{0.27}{\scriptstyle\pm0.01}$ & $0.39{\scriptstyle\pm0.01}$ & $\mathbf{0.53}{\scriptstyle\pm0.02}$ & $0.25{\scriptstyle\pm0.02}$ & $0.39{\scriptstyle\pm0.02}$ & $0.47{\scriptstyle\pm0.04}$ & $0.22{\scriptstyle\pm0.04}$ & $\mathbf{0.40}{\scriptstyle\pm0.04}$ & $0.44{\scriptstyle\pm0.15}$ \\
    0.5 & $\mathbf{0.29}{\scriptstyle\pm0.01}$ & $\mathbf{0.37}{\scriptstyle\pm0.01}$ & $0.60{\scriptstyle\pm0.02}$ & $0.27{\scriptstyle\pm0.01}$ & $\mathbf{0.37}{\scriptstyle\pm0.02}$ & $0.54{\scriptstyle\pm0.03}$ & $0.22{\scriptstyle\pm0.06}$ & $0.33{\scriptstyle\pm0.11}$ & $\mathbf{0.62}{\scriptstyle\pm0.27}$ \\
    0.7 & $\mathbf{0.29}{\scriptstyle\pm0.00}$ & $\mathbf{0.35}{\scriptstyle\pm0.01}$ & $0.68{\scriptstyle\pm0.02}$ & $0.28{\scriptstyle\pm0.01}$ & $0.34{\scriptstyle\pm0.02}$ & $0.65{\scriptstyle\pm0.01}$ & $0.23{\scriptstyle\pm0.07}$ & $0.25{\scriptstyle\pm0.10}$ & $\mathbf{0.86}{\scriptstyle\pm0.13}$ \\
    0.9 & $\mathbf{0.29}{\scriptstyle\pm0.01}$ & $\mathbf{0.32}{\scriptstyle\pm0.01}$ & $0.81{\scriptstyle\pm0.04}$ & $0.28{\scriptstyle\pm0.02}$ & $0.31{\scriptstyle\pm0.02}$ & $0.77{\scriptstyle\pm0.03}$ & $0.19{\scriptstyle\pm0.06}$ & $0.19{\scriptstyle\pm0.07}$ & $\mathbf{0.96}{\scriptstyle\pm0.05}$ \\
    \bottomrule
  \end{tabular}
  \caption{Level-matched success at the end of training, with the joint rate $p(\mathrm{correct}\wedge\mathrm{short})$
  (``both'') and the two marginals as seed mean ${\scriptstyle\pm}$ seed standard deviation. The best of the three methods per metric is in bold.}
  \label{tab:front-metrics}
\end{table}

\begin{table}[H]
  \centering
  \scriptsize\setlength{\tabcolsep}{2.6pt}
  \begin{tabular}{l ccc ccc}
    \toprule
    & \multicolumn{3}{c}{RLOO ($r=1$)} & \multicolumn{3}{c}{GRPO} \\
    \cmidrule(lr){2-4}\cmidrule(lr){5-7}
    $\lambda_{\mathrm{short}}$ & both & correct & short & both & correct & short \\
    \midrule
    \multicolumn{7}{l}{\emph{GSM8K test (in distribution)}} \\
    0.1 & $0.55{\scriptstyle\pm0.11}$ & $0.70{\scriptstyle\pm0.03}$ & $0.74{\scriptstyle\pm0.18}$ & $0.15{\scriptstyle\pm0.01}$ & $0.15{\scriptstyle\pm0.01}$ & $1.00{\scriptstyle\pm0.00}$ \\
    0.3 & $0.61{\scriptstyle\pm0.03}$ & $0.68{\scriptstyle\pm0.02}$ & $0.86{\scriptstyle\pm0.06}$ & $0.15{\scriptstyle\pm0.01}$ & $0.15{\scriptstyle\pm0.01}$ & $1.00{\scriptstyle\pm0.00}$ \\
    0.5 & $0.52{\scriptstyle\pm0.22}$ & $0.55{\scriptstyle\pm0.24}$ & $0.93{\scriptstyle\pm0.05}$ & $0.15{\scriptstyle\pm0.01}$ & $0.15{\scriptstyle\pm0.01}$ & $1.00{\scriptstyle\pm0.00}$ \\
    0.7 & $0.41{\scriptstyle\pm0.27}$ & $0.43{\scriptstyle\pm0.28}$ & $0.96{\scriptstyle\pm0.04}$ & $0.15{\scriptstyle\pm0.01}$ & $0.15{\scriptstyle\pm0.01}$ & $1.00{\scriptstyle\pm0.00}$ \\
    0.9 & $0.12{\scriptstyle\pm0.01}$ & $0.12{\scriptstyle\pm0.01}$ & $1.00{\scriptstyle\pm0.00}$ & $0.15{\scriptstyle\pm0.01}$ & $0.15{\scriptstyle\pm0.01}$ & $1.00{\scriptstyle\pm0.00}$ \\
    \midrule
    \multicolumn{7}{l}{\emph{MATH-500, numeric answers (out of distribution)}} \\
    0.1 & $0.17{\scriptstyle\pm0.06}$ & $0.46{\scriptstyle\pm0.02}$ & $0.26{\scriptstyle\pm0.12}$ & $0.15{\scriptstyle\pm0.00}$ & $0.15{\scriptstyle\pm0.00}$ & $1.00{\scriptstyle\pm0.00}$ \\
    0.3 & $0.23{\scriptstyle\pm0.05}$ & $0.42{\scriptstyle\pm0.03}$ & $0.41{\scriptstyle\pm0.12}$ & $0.16{\scriptstyle\pm0.00}$ & $0.16{\scriptstyle\pm0.00}$ & $1.00{\scriptstyle\pm0.00}$ \\
    0.5 & $0.24{\scriptstyle\pm0.06}$ & $0.33{\scriptstyle\pm0.10}$ & $0.65{\scriptstyle\pm0.20}$ & $0.15{\scriptstyle\pm0.01}$ & $0.15{\scriptstyle\pm0.01}$ & $1.00{\scriptstyle\pm0.00}$ \\
    0.7 & $0.21{\scriptstyle\pm0.06}$ & $0.26{\scriptstyle\pm0.10}$ & $0.80{\scriptstyle\pm0.18}$ & $0.15{\scriptstyle\pm0.00}$ & $0.15{\scriptstyle\pm0.00}$ & $1.00{\scriptstyle\pm0.00}$ \\
    0.9 & $0.14{\scriptstyle\pm0.01}$ & $0.14{\scriptstyle\pm0.01}$ & $1.00{\scriptstyle\pm0.00}$ & $0.15{\scriptstyle\pm0.00}$ & $0.15{\scriptstyle\pm0.00}$ & $1.00{\scriptstyle\pm0.00}$ \\
    \bottomrule
  \end{tabular}
  \caption{The quantities of \cref{tab:front-metrics} for the two methods trained on the weighted sum of the rewards. RLOO behaves like GDPO, with a wide seed spread at the intermediate levels. GRPO ends at the same point at every level, always short and rarely correct. The joint rate of PowerRL at $r=0.5$ is the highest of the five methods at every level.}
  \label{tab:front-metrics-sum}
\end{table}

\subsection{Training Curves for Different Estimators}
\label{app:gsm8k-curves}

\begin{figure}[h]
  \centering
  \includegraphics[width=\textwidth]{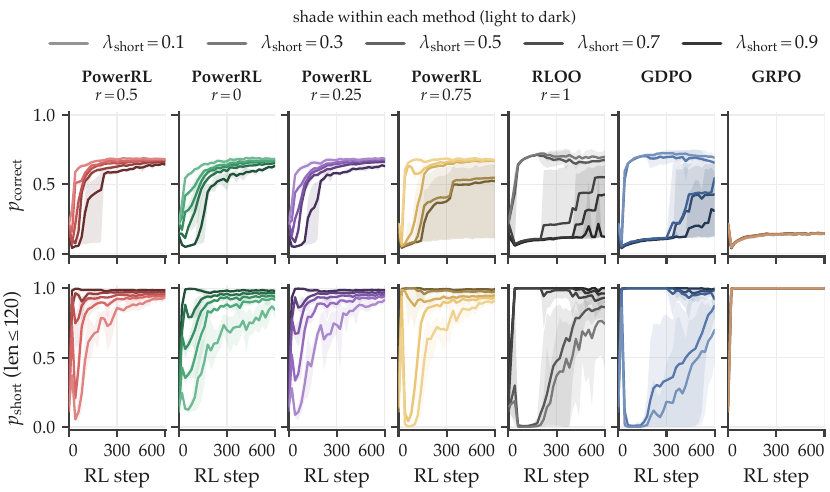}
  \caption{Training curves of the GSM8K experiment on GSM8K test: $p_{\mathrm{correct}}$ (top) and
  $p_{\mathrm{short}}$ (bottom) of each level, seed mean with the seed range shaded, for PowerRL at
  $r=0.5$, then $r=0$, $0.25$, $0.75$ and $1$ (RLOO), GDPO and GRPO.}
  \label{fig:gsm8k-curves}
\end{figure}

\ifdefined\gsmDetailsInAppendix
The left panels of \cref{fig:gsm8k-reliability} show the equal-weight runs of \cref{fig:gsm8k-curves}, with every seed drawn under the mean. The right panel uses the joint rates measured at the final checkpoint and reported in \cref{tab:front-metrics,tab:front-metrics-sum}.
\fi

\Cref{fig:gsm8k-curves} adds to the methods of \cref{fig:gsm8k} the additional values of $r$ trained
under the same settings.
RLOO ($r=1$) behaves like GDPO: the brevity-leaning levels become short at once and stay
incorrect for most of the run, with a wide seed spread, while only the correctness-leaning levels become
correct.
Between the endpoints the curvature sets which objective each level picks up first.
At $r=0.25$ and $r=0$ every level is correct within the first two hundred steps, but the correctness-leaning
levels take several hundred steps to become short; at $r=0.75$ the brevity-leaning levels stay short but
their correctness arrives late, with a wide seed spread, and in one of the five runs the two most brevity-leaning levels stay incorrect to the end.
$r=0.5$ is the value at which every level reaches both objectives earliest.

\paragraph{GRPO collapses at every level.}
GRPO is trained on the same weighted reward as RLOO and differs only in dividing the advantage by the standard
deviation of the rewards in the group. Both methods move every level to the short corner at the start of training.
Under RLOO the two levels with $\lambda_{\mathrm{short}}<0.5$ soon return to reasoning, and under GRPO no level
recovers (\cref{fig:gsm8k-curves}). The division explains the difference. Once most responses are short, many groups contain no correct response, and
their responses differ only in the length reward. Under RLOO the advantages in such a group are proportional to
$\lambda_{\mathrm{short}}$. At a small $\lambda_{\mathrm{short}}$ these groups push only weakly toward short
responses, and the groups that contain a correct response can still push the policy to correctness. Under GRPO every group is rescaled
to unit variance (\aref{app:implicit}), so these groups push toward short responses equally strongly at every
level. The weights therefore no longer distinguish the levels, and all five end at the same point
(\cref{tab:front-metrics-sum}).

\section{Reasoning Effort Control}
\label{app:exp-effort}

\subsection{Setup}
\label{app:params-effort}

\Cref{tab:effort-settings} lists the training settings of PowerRL next to those that ORBIT states.

\begin{table}[!htb]
  \centering
  \scriptsize
  \setlength{\tabcolsep}{3pt}\renewcommand{\arraystretch}{1.15}
  \fitwidth{\begin{tabular}{>{\bfseries}l l l}
    \toprule
    \normalfont\textbf{Hyperparameter} & PowerRL ($r=0.5$) & ORBIT \\
    \midrule
    Gradient estimator & PowerRL (cont.), $r=0.5$ & GRPO (DAPO recipe), then on-policy distillation \\
    Training stages & 1 & one RL stage per mode, then merging and distillation \\
    Start model & DeepSeek-R1-Distill-Qwen-1.5B & DeepSeek-R1-Distill-Qwen-1.5B \\
    Training data & DAPO-Math-17k & DAPO-Math-17k \\
    Conditioning & system prompt & system prompt \\
    Weight $\lambda_{\mathrm{length}}$ / mode & $\{0,0.2,0.4,0.6,0.8\}$ & Xhigh, High, Mid, Low \\
    Weight $\lambda_{\mathrm{correct}}$ & $1-\lambda_{\mathrm{length}}$ & -- \\
    Rewards & correctness, length & correctness, truncation at the mode's budget \\
    Optimizer & AdamW & -- \\
    Learning rate / schedule & $10^{-6}$ / constant & $10^{-6}$ / no warm-up \\
    Prompts $\times$ rollouts / step & $128\times16$ & $256\times8$, kept from a rejection pool of 512 \\
    Policy epochs & 1 & -- \\
    Entropy coef.\ / KL loss & 0 / disabled & -- / 1.0 in distillation \\
    Max.\ response (training) & 16,384 & 16K / 8K / 4K / 2K by mode \\
    Training steps & 1,500 & 1,500 in total \\
    Steps per stage & 1,500 & Xhigh 1,000, High 200, Mid 140, Low 120, distillation 40 \\
    Max.\ response (evaluation) & 49,152 & 49,152 \\
    Val.\ rollouts (AIME / MMLU-Pro) & 32 / 1 & 32 / 1 \\
    Val.\ temp.\ / top-$p$ / top-$k$ & 0.6 / 0.95 / 20 & 0.6 / 0.95 / 20 \\
    Evaluation sets & AIME 24/25, MMLU-Pro & AIME 24/25, MMLU-Pro \\
    Hardware & 8 NVIDIA GB300 & -- \\
    GPU hours & 376 & -- \\
    \bottomrule
  \end{tabular}}
  \caption{Training hyperparameters of the reasoning-effort experiment.
  The ORBIT column lists the settings stated by \citet{liang2026orbit}, and a dash marks a setting that they do not state. ORBIT is not retrained.}
  \label{tab:effort-settings}
\end{table}

\paragraph{Notes.}
The length reward is $R_{\mathrm{len}}=\max(0,1-\ell/L)$ for a response of $\ell$ tokens, with $L$ the
training response limit. Correctness requires the final answer in the last
\texttt{\textbackslash boxed\{\}} to match the reference (math-verify for numeric answers, the option
letter for multiple choice).
The five levels of PowerRL are stated with system prompts, the Xhigh, High, Mid and Low instructions of ORBIT and one additional instruction between Mid and Low.
ORBIT discards the prompts whose rollouts are all correct or all wrong, and its distillation stage uses 1,024 prompts per step with one rollout each. Our evaluation uses the decoding configuration that \citet{liang2026orbit} apply to all methods, and length is the mean number of
generated tokens. The values of ORBIT and of all other methods in \cref{fig:effort} are those reported by \citet{liang2026orbit}.
As a check, we also evaluated the initial model ourselves, and its accuracy is within one point and its mean response length within 0.5K tokens of the values that they report (\cref{tab:effort-levels}).
The other methods are TLMRE~\citep{arora2025efficient}, AdaptThink~\citep{zhang2025adaptthink}, AutoThink~\citep{tu2025autothink}, Laser-DE~\citep{liu2025laser}, L1-Max~\citep{aggarwal2025l1} and Thinkless~\citep{fang2025thinkless}.
A method marked with $*$ builds on DeepScaleR-1.5B~\citep{luo2025deepscaler} and the others build on DeepSeek-R1-Distill-Qwen-1.5B.

\paragraph{GDPO under the same recipe.}
\label{app:effort-curves}
We also train GDPO with the same settings as PowerRL, changing only the gradient
estimator. At all five levels, including $\lambda_{\mathrm{length}}=0$, responses shrink from about 8K tokens to a single token within 130 training steps (\cref{fig:train-effort}),
and AIME accuracy is zero from step 100 on.
Almost all groups then have identical rewards and zero advantages, so we stop at step 135 and omit GDPO from \cref{fig:effort} and \cref{tab:effort-hv}.

\subsection{Hypervolume, Per-Level Results and Training Curves}
\label{app:effort-hv}

\begin{figure}[H]
  \centering
  \includegraphics[width=0.8\textwidth]{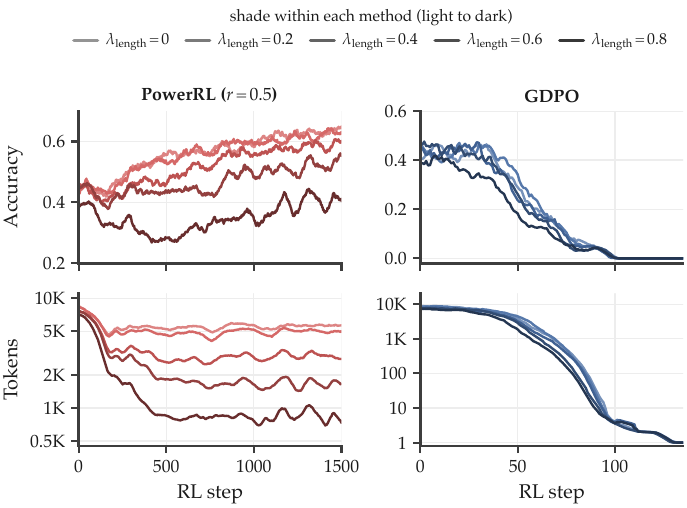}
  \caption{\textbf{Training curves of reasoning effort control.}
  The levels of PowerRL separate in response length within the first few hundred steps and keep their order for the rest of training. Accuracy rises at the levels with a small $\lambda_{\mathrm{length}}$ and stays close to its initial value at the largest $\lambda_{\mathrm{length}}$. Under GDPO the five levels shorten together until the response is empty and the accuracy is zero. The curves here and in \cref{fig:train-pdb,fig:train-search} are computed from the responses sampled for training at each step, so their values differ from the final evaluation, and every curve is a moving average over training steps.}
  \label{fig:train-effort}
\end{figure}

\Cref{tab:effort-hv} reports the hypervolume of each method, \cref{tab:effort-levels} the results at every level, and \cref{fig:train-effort} the training curves.

\begin{table}[H]
  \centering
  \scriptsize\setlength{\tabcolsep}{4pt}
  \begin{tabular}{lccc}
  \toprule
   & AIME 2024 & AIME 2025 & MMLU-Pro \\
  \midrule
  PowerRL ($r=0.5$) & $\mathbf{0.356}$ & $\mathbf{0.275}$ & $\mathbf{0.395}$ \\
  ORBIT & $0.319$ & $0.243$ & $0.377$ \\
  \midrule
  TLMRE & $0.029$ & $0.029$ & $0.245$ \\
  AdaptThink & $0.135$ & $0.108$ & $0.277$ \\
  AutoThink & $0.102$ & $0.080$ & $0.263$ \\
  Laser-DE & $0.153$ & $0.119$ & $0.325$ \\
  AutoThink$^*$ & $0.178$ & $0.131$ & $0.309$ \\
  L1-Max$^*$ & $0.187$ & $0.181$ & $0.361$ \\
  Thinkless$^*$ & $0.090$ & $0.070$ & $0.210$ \\
  \bottomrule
  \end{tabular}
  \caption{Hypervolume of the (accuracy, length reward) front with respect to the origin,
  with length reward $\max(0,1-\bar\ell/L)$ for the mean output length $\bar\ell$ of a level and $L=16{,}384$.
  The rows from ORBIT down use the results of \citet{liang2026orbit}, and a single operating point is a front of one point.}
  \label{tab:effort-hv}
\end{table}

\begin{table}[H]
  \centering
  \scriptsize\setlength{\tabcolsep}{4pt}
  \begin{tabular}{llcccccc}
  \toprule
   & & \multicolumn{2}{c}{AIME 2024} & \multicolumn{2}{c}{AIME 2025} & \multicolumn{2}{c}{MMLU-Pro} \\
  \cmidrule(lr){3-4}\cmidrule(lr){5-6}\cmidrule(lr){7-8}
  Method & level & accuracy & tokens & accuracy & tokens & accuracy & tokens \\
  \midrule
  PowerRL ($r=0.5$) & $\lambda_{\mathrm{length}}=0.0$ & 43.0 & 8.4 & 31.6 & 8.3 & 41.6 & 3.8 \\
   & $\lambda_{\mathrm{length}}=0.2$ & 42.8 & 7.4 & 30.5 & 7.2 & 41.5 & 3.0 \\
   & $\lambda_{\mathrm{length}}=0.4$ & 36.6 & 4.4 & 29.0 & 3.3 & 39.9 & 1.8 \\
   & $\lambda_{\mathrm{length}}=0.6$ & 30.8 & 2.2 & 22.0 & 1.7 & 37.4 & 1.0 \\
   & $\lambda_{\mathrm{length}}=0.8$ & 16.1 & 1.0 & 14.8 & 0.8 & 33.4 & 0.6 \\
  \midrule
  ORBIT & Xhigh & 42.6 & 8.5 & 31.1 & 7.8 & 41.2 & 4.4 \\
   & High & 38.8 & 7.7 & 30.2 & 7.4 & 41.7 & 3.4 \\
   & Mid & 34.5 & 5.6 & 26.0 & 4.9 & 38.2 & 2.0 \\
   & Low & 28.7 & 2.7 & 21.1 & 2.3 & 38.1 & 1.4 \\
  \midrule
  TLMRE & -- & 28.1 & 14.7 & 22.1 & 14.2 & 34.3 & 4.7 \\
  AdaptThink & -- & 25.2 & 7.6 & 21.3 & 8.1 & 36.9 & 4.1 \\
  AutoThink & -- & 31.0 & 11.0 & 22.8 & 10.6 & 36.3 & 4.5 \\
  Laser-DE & -- & 30.6 & 8.2 & 22.0 & 7.5 & 37.8 & 2.3 \\
  AutoThink$^*$ & -- & 39.5 & 9.0 & 29.0 & 9.0 & 39.6 & 3.6 \\
  L1-Max$^*$ & -- & 23.6 & 3.4 & 22.3 & 3.1 & 39.5 & 1.4 \\
  Thinkless$^*$ & -- & 27.8 & 11.1 & 21.8 & 11.1 & 35.2 & 6.6 \\
  \midrule
  Initial model & -- & 28.6 & 18.8 & 22.8 & 18.5 & 35.5 & 7.2 \\
  \bottomrule
  \end{tabular}
  \caption{Reasoning-effort results per level. Accuracy is in percent and tokens is the mean number of output tokens in thousands, with 32 rollouts per AIME problem and one per MMLU-Pro question.
  The rows of PowerRL are our evaluation, and all other rows are reported by \citet{liang2026orbit}.}
  \label{tab:effort-levels}
\end{table}

\section{Precise Code Debugging}
\label{app:exp-pdb}

\subsection{Setup}
\label{app:params-pdb}

\Cref{tab:pdb-settings} lists the training settings of the three methods.

\begin{table}[!htb]
  \centering
  \scriptsize
  \setlength{\tabcolsep}{3pt}\renewcommand{\arraystretch}{1.15}
  \fitwidth{\begin{tabular}{>{\bfseries}l l l l}
    \toprule
    \normalfont\textbf{Hyperparameter} & PowerRL ($r=0.5$) & GDPO & PreciseCoder \\
    \midrule
    Gradient estimator & PowerRL (cont.), $r=0.5$ & GDPO & GDPO \\
    Batch normalization & none & batch whitening & batch whitening \\
    First objective & pass & pass & pass \\
    Second objective & edit precision (continuous) & edit precision (continuous) & F1 of precision and recall \\
    Weight $\lambda_{\mathrm{precision}}$ & $\{0.1,0.3,0.5,0.7,0.9\}$ & $\{0.1,0.3,0.5,0.7,0.9\}$ & $\{0.1,0.3,0.5,0.7,0.9\}$ \\
    Weight $\lambda_{\mathrm{pass}}$ & $1-\lambda_{\mathrm{precision}}$ & $1-\lambda_{\mathrm{precision}}$ & $1-\lambda_{\mathrm{precision}}$ \\
    Model & Qwen3.5-9B & Qwen3.5-9B & Qwen3.5-9B \\
    Training data & PDB-Single & PDB-Single & PDB-Single \\
    Optimizer & AdamW & AdamW & AdamW \\
    Learning rate / schedule & $2\times10^{-6}$ / constant & $2\times10^{-6}$ / constant & $2\times10^{-6}$ / constant \\
    Weight decay / grad.\ clipping & 0.01 / 1 & 0.01 / 1 & 0.01 / 1 \\
    Prompts $\times$ rollouts / step & $32\times16$ & $32\times16$ & $32\times16$ \\
    Policy epochs / minibatch size & 1 / 16 prompts & 1 / 16 prompts & 1 / 16 prompts \\
    Policy clip ratio & 0.2 / 0.28 & 0.2 / 0.28 & 0.2 / 0.28 \\
    Entropy coef.\ / KL loss & 0 / disabled & 0 / disabled & 0 / disabled \\
    Loss aggregation & token-mean & token-mean & token-mean \\
    Max.\ prompt / thinking / response & 4,096 / 4,096 / 6,144 & 4,096 / 4,096 / 6,144 & 4,096 / 4,096 / 6,144 \\
    Rollout temperature & 1.0 & 1.0 & 1.0 \\
    Training steps & 300 & 300 & 300 \\
    Val.\ rollouts / temp.\ / top-$p$,$k$ & 8 / 0.6 / 0.95 / 10 & 8 / 0.6 / 0.95 / 10 & 8 / 0.6 / 0.95 / 10 \\
    Evaluation sets & PDB-Single held-out, PDB-Wild & PDB-Single held-out, PDB-Wild & PDB-Single held-out, PDB-Wild \\
    Hardware & 4 NVIDIA GH200 & 4 NVIDIA GH200 & 4 NVIDIA GH200 \\
    GPU hours & 91 & 98 & 96 \\
    \bottomrule
  \end{tabular}}
  \caption{Training hyperparameters of the precise code debugging experiment.}
  \label{tab:pdb-settings}
\end{table}

\paragraph{Notes.}
Edit precision is the fraction of edited lines that PDB's evaluator verifies as necessary (single-line
mode, tolerance 2, during training; multi-line mode, tolerance 1, at evaluation); an empty edit scores
zero.
PreciseCoder's second objective is $\mathrm{F1}=2\,\mathrm{precision}\,\tilde r/(\mathrm{precision}+\tilde r)$ with
$\tilde r=1$ if the program passes and the recall otherwise.
The level is stated in the prompt as ``Edit budget level: $\lambda_{\mathrm{precision}}$''.
PDB has no official split of PDB-Single, so we hold out 1,205 of its buggy programs for evaluation and
train on the other 5,276, each paired with the five levels (26,380 prompts). Evaluation uses the step-300 checkpoint on the PDB-Single held-out set (1,205 programs) and PDB-Wild (480 tasks, with 34 from
BigCodeBench~\citep{zhuo2025bigcodebench}, 218 from LiveCodeBench~\citep{jain2025livecodebench} and 228 from SWE-smith~\citep{yang2025swesmith}).

\paragraph{Differences from PreciseCoder's recipe.}
PreciseCoder is trained with the reward and optimizer of \citet{zhan2026precisecoder} but under the
settings above, which all three methods share.
The original recipe uses 6 rollouts per prompt, learning rate $10^{-6}$, a KL penalty of 0.005, 2 epochs, a minimal-edit prompt and no preference conditioning; here every method uses 16
rollouts, learning rate $2\times10^{-6}$, no KL penalty, 300 steps, and five $\lambda$-conditioned levels.

\paragraph{Evaluation pipelines.}
The PDB-Single held-out set and the BigCodeBench and LiveCodeBench parts of PDB-Wild are evaluated with the training
framework's validation loop.
SWE-smith tasks need their repositories' Docker images, so they are evaluated on them with
PDB's evaluator.

\subsection{Hypervolume, Per-Level Results and Training Curves}
\label{app:pdb-levels}

\begin{figure}[!htb]
  \centering
  \includegraphics[width=0.85\textwidth]{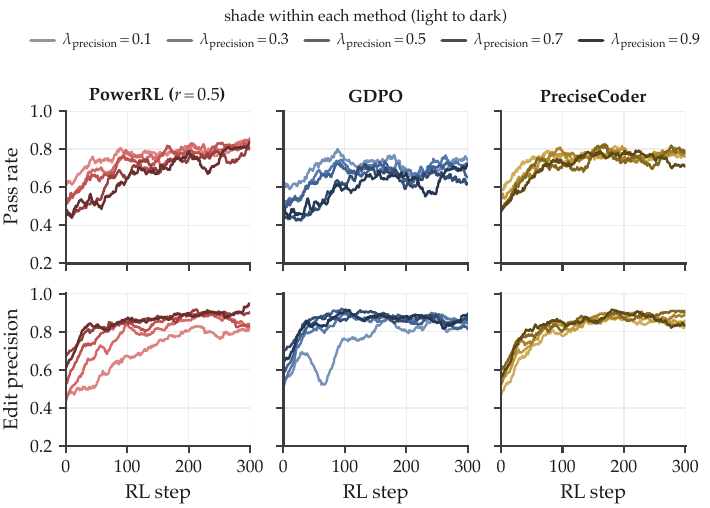}
  \caption{\textbf{Training curves of precise code debugging.}
  Pass rate and edit precision of each level on the training set.}
  \label{fig:train-pdb}
\end{figure}

\Cref{tab:pdb-hv} reports the hypervolume of each method, \cref{tab:pdb-levels} the results at every level, and \cref{fig:train-pdb} the training curves.

\begin{table}[H]
  \centering
  \scriptsize\setlength{\tabcolsep}{3pt}
  \begin{tabular}{lcccc}
  \toprule
   & PDB-Single held-out & PDB-Wild & BCB+LCB & SWE-smith \\
  \midrule
  PowerRL ($r=0.5$) & $\mathbf{0.514}$\,{\scriptsize[0.489, 0.540]} & $\mathbf{0.131}$\,{\scriptsize[0.109, 0.155]} & $\mathbf{0.220}$\,{\scriptsize[0.180, 0.268]} & $\mathbf{0.060}$\,{\scriptsize[0.042, 0.082]} \\
  GDPO & $0.485$\,{\scriptsize[0.461, 0.510]} & $0.094$\,{\scriptsize[0.077, 0.115]} & $0.187$\,{\scriptsize[0.151, 0.229]} & $0.027$\,{\scriptsize[0.017, 0.040]} \\
  PreciseCoder & $0.492$\,{\scriptsize[0.469, 0.517]} & $0.107$\,{\scriptsize[0.089, 0.130]} & $0.198$\,{\scriptsize[0.164, 0.241]} & $0.039$\,{\scriptsize[0.026, 0.058]} \\
  \bottomrule
  \end{tabular}
  \caption{Hypervolume of the (pass rate, edit precision) front with respect to the origin, with 95\%
  bootstrap intervals over problems (2,000 resamples).
  PDB-Wild pools BCB+LCB (252 tasks) and SWE-smith (228 tasks).}
  \label{tab:pdb-hv}
\end{table}

\begin{table}[H]
  \centering
  \scriptsize\setlength{\tabcolsep}{4pt}
  \begin{tabular}{lccccccccc}
  \toprule
   & \multicolumn{3}{c}{PowerRL ($r=0.5$)} & \multicolumn{3}{c}{GDPO} & \multicolumn{3}{c}{PreciseCoder} \\
  \cmidrule(lr){2-4}\cmidrule(lr){5-7}\cmidrule(lr){8-10}
  $\lambda_{\mathrm{precision}}$ & pass & precision & F1 & pass & precision & F1 & pass & precision & F1 \\
  \midrule
  \multicolumn{10}{l}{\emph{PDB-Single held-out set}} \\
  0.1 & $\mathbf{0.643}$ & 0.700 & 0.713 & 0.617 & 0.711 & 0.718 & $\mathbf{0.643}$ & $\mathbf{0.732}$ & $\mathbf{0.738}$ \\
  0.3 & 0.630 & 0.749 & $\mathbf{0.743}$ & 0.581 & $\mathbf{0.759}$ & 0.739 & $\mathbf{0.641}$ & 0.736 & 0.739 \\
  0.5 & 0.601 & $\mathbf{0.777}$ & $\mathbf{0.755}$ & 0.573 & 0.769 & 0.745 & $\mathbf{0.636}$ & 0.749 & 0.749 \\
  0.7 & 0.578 & $\mathbf{0.790}$ & $\mathbf{0.755}$ & 0.533 & 0.784 & 0.739 & $\mathbf{0.617}$ & 0.760 & 0.752 \\
  0.9 & 0.530 & $\mathbf{0.807}$ & 0.747 & 0.518 & 0.792 & 0.737 & $\mathbf{0.626}$ & 0.766 & $\mathbf{0.758}$ \\
  \multicolumn{10}{l}{\emph{PDB-Wild}} \\
  0.1 & $\mathbf{0.293}$ & $\mathbf{0.399}$ & $\mathbf{0.408}$ & 0.248 & 0.350 & 0.359 & 0.276 & 0.375 & 0.376 \\
  0.3 & $\mathbf{0.286}$ & $\mathbf{0.425}$ & $\mathbf{0.417}$ & 0.231 & 0.377 & 0.365 & 0.276 & 0.378 & 0.377 \\
  0.5 & $\mathbf{0.283}$ & $\mathbf{0.439}$ & $\mathbf{0.420}$ & 0.233 & 0.381 & 0.364 & 0.273 & 0.385 & 0.382 \\
  0.7 & $\mathbf{0.274}$ & $\mathbf{0.442}$ & $\mathbf{0.414}$ & 0.204 & 0.372 & 0.342 & 0.262 & 0.384 & 0.376 \\
  0.9 & 0.257 & $\mathbf{0.448}$ & $\mathbf{0.407}$ & 0.198 & 0.372 & 0.338 & $\mathbf{0.259}$ & 0.389 & 0.381 \\
  \bottomrule
  \end{tabular}
  \caption{Pass rate, edit precision and F1 per level on PDB (mean over 8 samples per problem); the
  best value per metric at each level is in bold.
  F1 is the second objective of PreciseCoder as defined in \aref{app:params-pdb}.
  Averaged over the five levels, the F1 of PowerRL exceeds that of PreciseCoder by $0.035$ on PDB-Wild
  (95\% bootstrap interval $[0.015, 0.054]$ over problems).}
  \label{tab:pdb-levels}
\end{table}

\section{Search Agent}
\label{app:exp-search}

\subsection{Setup}
\label{app:params-search}

\Cref{tab:search-settings} lists the training settings of the four methods.

\begin{table}[!htb]
  \centering
  \scriptsize
  \setlength{\tabcolsep}{3pt}\renewcommand{\arraystretch}{1.15}
  \fitwidth{\begin{tabular}{>{\bfseries}l l l l l}
    \toprule
    \normalfont\textbf{Hyperparameter} & PowerRL ($r=0.5$) & GDPO & AnySearch & Search-R1 \\
    \midrule
    Gradient estimator & PowerRL (cont.), $r=0.5$ & GDPO & official implementation & GRPO \\
    Conditioning & $\lambda_{\mathrm{cost}}$ in the prompt & $\lambda_{\mathrm{cost}}$ in the prompt & budget $B$ in the prompt & none \\
    Weight $\lambda_{\mathrm{cost}}$ / budget $B$ & $\{0,0.2,0.4,0.6,0.8\}$ & $\{0,0.2,0.4,0.6,0.8\}$ & official curriculum & -- \\
    Weight $\lambda_{\mathrm{EM}}$ & $1-\lambda_{\mathrm{cost}}$ & $1-\lambda_{\mathrm{cost}}$ & -- & -- \\
    Rewards & EM, search cost & EM, search cost & \begin{tabular}[t]{@{}l@{}}$0.5\,R_{\mathrm{acc}}+0.15\,R_{\mathrm{format}}$\\$+\,0.05\,R_{\mathrm{length}}+\gamma_q\,R_{\mathrm{tool}}$\end{tabular} & EM \\
    Curriculum & none & none & Phase I 1--60, Phase II 61--150 & none \\
    Model & Qwen3.5-4B (thinking) & Qwen3.5-4B (thinking) & Qwen3.5-4B (thinking) & Qwen3.5-4B (thinking) \\
    Training data & HotpotQA, MuSiQue train & HotpotQA, MuSiQue train & HotpotQA, MuSiQue train & HotpotQA, MuSiQue train \\
    Optimizer & AdamW & AdamW & AdamW & AdamW \\
    Learning rate / schedule & $10^{-6}$ / constant & $10^{-6}$ / constant & $10^{-6}$ / constant & $10^{-6}$ / constant \\
    Weight decay / grad.\ clipping & 0.01 / 1 & 0.01 / 1 & 0.01 / 1 & 0.01 / 1 \\
    Prompts $\times$ rollouts / step & $128\times16$ & $128\times16$ & $128\times16$ & $128\times16$ \\
    Policy epochs & 1 & 1 & 1 & 1 \\
    Entropy coef.\ / KL loss & 0 / disabled & 0 / disabled & 0 / disabled & 0 / disabled \\
    Loss aggregation & token-mean & token-mean & token-mean & token-mean \\
    Max.\ searches / turns & 8 / 11 & 8 / 11 & 8 / 11 & 8 / 11 \\
    Max.\ tokens / turn, trajectory & 2,048 / 8,192 & 2,048 / 8,192 & 2,048 / 8,192 & 2,048 / 8,192 \\
    Rollout temperature & 1.0 & 1.0 & 1.0 & 1.0 \\
    Training steps & 150 & 150 & 150 & 150 \\
    Val.\ rollouts / temp.\ / top-$p$,$k$ & 1 / 0.6 / 0.95 / 10 & 1 / 0.6 / 0.95 / 10 & 1 / 0.6 / 0.95 / 10 & 1 / 0.6 / 0.95 / 10 \\
    Evaluation sets & HotpotQA, MuSiQue dev & HotpotQA, MuSiQue dev & HotpotQA, MuSiQue dev & HotpotQA, MuSiQue dev \\
    Hardware & 4 NVIDIA GH200 & 4 NVIDIA GH200 & 4 NVIDIA GH200 & 4 NVIDIA GH200 \\
    GPU hours & 39 & 26 & 40 & 90 \\
    \bottomrule
  \end{tabular}}
  \caption{Training hyperparameters of the search-agent experiment.}
  \label{tab:search-settings}
\end{table}

\paragraph{Notes.}
The search-cost reward is $\max(0,1-n/8)$ for a trajectory that answers after $n$ searches and zero
otherwise; EM is exact match against any gold alias after answer normalization.
AnySearch uses the scalar reward of \citet{sun2026anysearch} shown in \cref{tab:search-settings}, with
the coefficients of its official implementation.
In it $R_{\mathrm{acc}}$ is EM, $R_{\mathrm{format}}$ indicates a trajectory in the required format, and
$R_{\mathrm{length}}$ falls linearly from $0$ to $-1$ between 2,048 and 3,072 generated tokens.
The budget term is
$R_{\mathrm{tool}}=\frac{B-n}{B}\big(1-\frac{n-n_{\min}}{n_{\max}-n_{\min}+10^{-6}}\big)$
for a correct trajectory with $n$ searches under budget $B$ and zero otherwise, where $n_{\min}$ and
$n_{\max}$ are the fewest and the most searches among the correct trajectories of the group.
Its weight $\gamma_q$ is $0.3$ times the fraction of correct trajectories in the group.
The PowerRL and GDPO level is stated in the prompt as ``Search budget level: $\lambda_{\mathrm{cost}}$'' with a one-sentence instruction, after
the Search-R1 instruction~\citep{jin2025searchr1}; AnySearch's prompt states ``You have a total of $B$
searches available''.
Search-R1 uses the instruction alone, with EM as its only reward and the GRPO advantage, on the same questions.
Its steps take the longest, as it issues the most searches per question.
In AnySearch's Phase I the budget state is shown after every search and $B$ decreases in equal blocks; in
Phase II the budget appears in the prompt only and $B$ is sampled adaptively.
Training uses 24,737 questions, about half from each dataset.
HotpotQA train contributes 12,000 questions stratified by its difficulty label (6,000 hard, 4,500 medium and 1,500 easy).
MuSiQue train contributes 6,000 of its 2-hop questions, all 4,387 3-hop questions and all 1,175 4-hop questions, with each 4-hop question included twice.
The prompt is at most 1,024 tokens and the 8,192-token trajectory limit includes retrieved text; a
trajectory that reaches a limit without an answer scores zero.
Retrieval uses e5-base-v2~\citep{wang2022e5} over the 2018 Wikipedia passages of
\citet{karpukhin2020dpr} (21M passages), top 3 passages per search, at most 768 tokens. Evaluation uses the step-150 checkpoint with one trajectory per question and level (per budget for
AnySearch, and one per question for Search-R1) on HotpotQA dev (fullwiki setting, 7,405 questions) and MuSiQue-Ans dev (2,417 questions:
2-hop 1,252, 3-hop 760, 4-hop 405).

\paragraph{Differences from AnySearch's recipe.}
AnySearch keeps the prompts, budget protocol, answer extraction, reward and curriculum of its official
implementation and otherwise uses the settings above, which all methods share.
The only difference from the official recipe is that there is no KL penalty (the official recipe uses
0.001).

\subsection{Hypervolume, Per-Level Results and Training Curves}
\label{app:search-levels}

\begin{figure}[!htb]
  \centering
  \includegraphics[width=\textwidth]{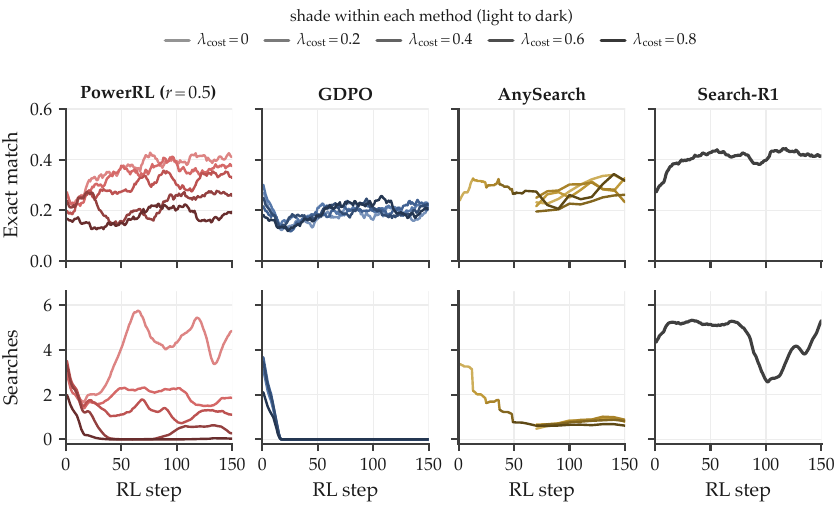}
  \caption{\textbf{Training curves of the search agent.}
  GDPO stops searching at every level within the first twenty steps and does not resume. The levels of PowerRL separate in the number of searches.}
  \label{fig:train-search}
\end{figure}

\Cref{tab:search-hv} reports the hypervolume of each method, \cref{tab:search-levels} the results at every level, and \cref{fig:train-search} the training curves.

\begin{table}[H]
  \centering
  \footnotesize
  \begin{tabular}{lcc}
  \toprule
   & HotpotQA & MuSiQue \\
  \midrule
  PowerRL ($r=0.5$) & $\mathbf{0.464}$\,{\scriptsize[0.454, 0.474]} & $\mathbf{0.247}$\,{\scriptsize[0.232, 0.262]} \\
  GDPO & $0.238$\,{\scriptsize[0.231, 0.249]} & $0.088$\,{\scriptsize[0.077, 0.099]} \\
  AnySearch & $0.358$\,{\scriptsize[0.350, 0.368]} & $0.174$\,{\scriptsize[0.163, 0.188]} \\
  Search-R1 & $0.231$\,{\scriptsize[0.225, 0.238]} & $0.119$\,{\scriptsize[0.110, 0.127]} \\
  \bottomrule
  \end{tabular}
  \caption{Hypervolume of the (EM, search-cost reward) front with respect to the origin, with 95\% bootstrap
  intervals over questions (2,000 resamples).
  The
  AnySearch front is taken over its eight budgets, and Search-R1 has a single operating point.}
  \label{tab:search-hv}
\end{table}

\begin{table}[H]
  \centering
  \scriptsize\setlength{\tabcolsep}{2.5pt}
  \fitwidth{\begin{tabular}{l ccccc ccccc cccccccc c}
  \toprule
   & \multicolumn{5}{c}{PowerRL ($r=0.5$), $\lambda_{\mathrm{cost}}$} & \multicolumn{5}{c}{GDPO, $\lambda_{\mathrm{cost}}$} & \multicolumn{8}{c}{AnySearch, $B$} & Search-R1 \\
  \cmidrule(lr){2-6}\cmidrule(lr){7-11}\cmidrule(lr){12-19}
   & 0.0 & 0.2 & 0.4 & 0.6 & 0.8 & 0.0 & 0.2 & 0.4 & 0.6 & 0.8 & 1 & 2 & 3 & 4 & 5 & 6 & 7 & 8 & -- \\
  \midrule
  \multicolumn{20}{l}{\emph{HotpotQA}} \\
  EM & \textbf{0.514} & 0.478 & 0.441 & 0.326 & 0.245 & 0.235 & \underline{0.238} & 0.237 & \underline{0.238} & 0.235 & 0.338 & 0.386 & 0.408 & 0.413 & 0.406 & 0.412 & \underline{0.414} & 0.412 & 0.496 \\
  F1 & \textbf{0.641} & 0.601 & 0.559 & 0.427 & 0.335 & 0.318 & \underline{0.323} & 0.321 & 0.322 & 0.319 & 0.439 & 0.491 & 0.516 & \underline{0.521} & 0.513 & 0.518 & \underline{0.521} & 0.520 & 0.620 \\
  Searches & 3.60 & 1.65 & 1.21 & 0.47 & 0.09 & 0.00 & 0.00 & 0.00 & 0.00 & 0.00 & 0.89 & 1.15 & 1.31 & 1.34 & 1.32 & 1.36 & 1.37 & 1.35 & 3.95 \\
  \midrule
  \multicolumn{20}{l}{\emph{MuSiQue}} \\
  EM & \textbf{0.299} & 0.238 & 0.197 & 0.112 & 0.077 & 0.083 & \underline{0.088} & 0.078 & 0.082 & 0.075 & 0.117 & 0.177 & 0.187 & 0.199 & 0.197 & 0.197 & 0.199 & \underline{0.204} & 0.290 \\
  F1 & \textbf{0.408} & 0.339 & 0.294 & 0.202 & 0.164 & 0.167 & \underline{0.173} & 0.166 & 0.164 & 0.162 & 0.209 & 0.268 & 0.279 & 0.295 & 0.293 & 0.292 & 0.290 & \underline{0.297} & 0.378 \\
  Searches & 4.47 & 1.46 & 0.82 & 0.19 & 0.03 & 0.00 & 0.00 & 0.00 & 0.00 & 0.00 & 0.95 & 1.34 & 1.53 & 1.60 & 1.61 & 1.61 & 1.63 & 1.62 & 4.29 \\
  \bottomrule
  \end{tabular}}
  \caption{Search-agent results per level at step 150, one trajectory per question and level; searches is
  the mean number of searches per question. MuSiQue pools its 2-, 3- and 4-hop questions. The highest EM and F1 in each
  row are in bold; the highest within each conditioned baseline are underlined (ties all marked). Search-R1 has no levels.}
  \label{tab:search-levels}
\end{table}

